\newif\ifelsevierclass
\elsevierclasstrue

\documentclass[11pt,nopreprintline]{elsarticle}
\biboptions{sort&compress}  

\usepackage{framed,multirow}
\usepackage{amsmath,amssymb,amsthm,bm,mathtools}
\usepackage{booktabs,tabularx,array,graphicx,xcolor}
\usepackage{lineno}
\usepackage{makecell}
\usepackage{subcaption}
\usepackage{placeins}
\usepackage[
    colorlinks=false,
    pdfborder={0 0 1},
    linkbordercolor={1 0 0},
    citebordercolor={1 0 0},
    urlbordercolor={1 0 0}
]{hyperref}
\usepackage[
left=3.8cm,
right=3.8cm,
top=4.8cm,
bottom=4.0cm
]{geometry}

\usepackage[ruled,vlined]{algorithm2e}
\SetKwInOut{KwRequire}{Require}
\SetKwInOut{KwEnsure}{Ensure}
\SetKwComment{tcp}{$\triangleright$\ }{}

\SetCommentSty{graycommentfont}
\DontPrintSemicolon

\theoremstyle{plain}
\newtheorem{theorem}{Theorem}[section]
\newtheorem{proposition}[theorem]{Proposition}
\newtheorem{corollary}[theorem]{Corollary}
\theoremstyle{definition}
\newtheorem{definition}[theorem]{Definition}
\theoremstyle{remark}
\newtheorem{remark}[theorem]{Remark}

\newcommand{\R}{\mathbb R}
\newcommand{\E}{\mathbb E}
\newcommand{\Prob}{\mathbb P}

\newcommand{\normM}[1]{\left\|#1\right\|_{\mathbf M}}

\usepackage[nolist]{acronym}
\begin{acronym}
\acro{PDE}{partial differential equation}
\acro{SciML}{scientific machine learning}
\acro{PINN}{physics-informed neural network}
\acro{DeepONet}{deep operator network}
\acro{FNO}{Fourier neural operator}
\acro{EDM}{elucidated diffusion model}
\acro{ODE}{ordinary differential equation}
\acro{SPD}{symmetric positive definite}
\acro{UQ}{uncertainty quantification}
\acro{ADR}{advection--diffusion--reaction}
\acro{PME}{porous medium equation}
\end{acronym}

\begin{document}


\ifelsevierclass
\begin{frontmatter}
\title{Lego-Diffusion: Compositional Structure-Preserving Generative Operators for Multiphysics PDEs from Sparse Observations}
\author[label1]{Bongseok Kim\fnref{equal}}
\author[label2]{Jiahao Zhang\fnref{equal}}
\author[label2]{Yueqi Wang}
\author[label1,label2]{Guang Lin\corref{cor1}}
\cortext[cor1]{Corresponding author.}
\ead{guanglin@purdue.edu}
\fntext[equal]{Equal contribution.}
\address[label1]{School of Mechanical Engineering, Purdue University,
West Lafayette, IN 47907, United States}
\address[label2]{Department of Mathematics, Purdue University,
West Lafayette, IN 47907, United States}
\else
\author{Bongseok Kim$^{1,\dagger}$, Jiahao Zhang$^{2,\dagger}$, Yueqi Wang$^2$, Guang Lin$^{1,2,*}$}
\date{}\maketitle
\begin{center}\small $^1$School of Mechanical Engineering, Purdue University\\
$^2$Department of Mathematics, Purdue University\\
West Lafayette, IN 47907, United States\\
$^\dagger$Equal contribution. $^*$Correspondence: guanglin@purdue.edu
\end{center}
\fi

\begin{NoHyper}
\begin{abstract}
Predicting the evolution of a physical system is difficult when the material and transport coefficients of the system are available only through sparse and noisy measurements. We propose Lego-Diffusion, which infers and assembles the operator blocks of discretized partial differential equations (PDEs) directly from coefficient measurements. 
In the offline stage, Lego-Diffusion trains a separate conditional diffusion model for each physical process, including diffusion, advection, reaction, drift, and forcing. 
Each conditional diffusion model maps sparse, noisy coefficient measurements to the corresponding operator block through a structure-preserving parameterization. The parameterization enforces the symmetry associated with dissipation or conservation. For linear systems, each generated sample then satisfies a discrete energy law under backward Euler or implicit midpoint time integration.
In the online stage, the trained diffusion models generate operator blocks conditioned on new coefficient measurements and assemble the generated blocks into multiple systems with different combinations of physical processes, without additional training. 
As a result, the plug-and-play design enables Lego-Diffusion to analyze a variety of multiphysics systems.
In numerical experiments, we compare Lego-Diffusion with DiffusionPDE on six two-dimensional problems, including porous-medium dynamics and forced Navier--Stokes flows. Relative to reference solutions computed with the exact coefficients, the final-time relative \(L^2\) errors range from \(0.72\%\) to \(7.38\%\) for Lego-Diffusion and from \(1.60\%\) to \(75.90\%\) for DiffusionPDE. On three three-dimensional problems, the corresponding ranges are \(3.48\%\)--\(7.24\%\) and \(9.47\%\)--\(32.97\%\), respectively.
Additionally, we derive an \textit{a priori} error bound in terms of the predicted operator blocks for exemplary linear PDEs.
\end{abstract}

\end{NoHyper}
\end{frontmatter}

\section{Introduction}
\label{Sec:intro}

Time-dependent \acp{PDE} govern the evolution of heat, mass, momentum, and other physical quantities in science and engineering. Classical discretization methods, including finite element~\cite{hughes2003finite} and finite difference methods~\cite{leveque2007finite}, provide accurate solutions, but repeated numerical solves become expensive across many coefficient realizations, initial conditions, and forcing terms. In practice, coefficient and forcing fields are often available only through sparse and noisy measurements, such as permeability measurements at a few wells or velocity and forcing measurements at a few flow stations. Applications with sparse coefficient measurements require predictions across many initial conditions and sources in the same uncertain medium, changing combinations of physical mechanisms, and reliable uncertainty estimates.

To reduce the cost of repeated predictions, \ac{SciML} combines learning algorithms with mathematical models and simulation data~\cite{stevens2020ai,karniadakis2021physics}. \Acp{PINN} incorporate governing equations into the training objective~\cite{raissi2019physics,lu2021deepxde,zheng2024hompinns}. However, each new problem instance typically requires a separate optimization, and incomplete coefficient observations prevent the \ac{PDE} residual from uniquely identifying the underlying coefficient field.

Operator learning learns mappings from problem inputs to solutions. Representative approaches include \acp{DeepONet}~\cite{lu2021learning}, \acp{FNO}~\cite{li2020fourier,kovachki2023neural}, Laplace neural operators~\cite{cao2024laplace}, and nonlocal kernel networks~\cite{you2022nonlocal}. Recent extensions accommodate multiple input function spaces~\cite{zhang2024d2no,zhang2024multioperator}, multiscale and multifidelity data~\cite{zhang2024bayesianmultiscale,lu2022multifidelity,howard2023multifidelity,moya2023bayesian}, and uncertainty quantification through Bayesian training, active learning, and conformal prediction~\cite{lin2023bdeeponet,moya2023deeponetgrid,winovich2026active,moya2025conformalized,mollaali2024conformalized}. Nevertheless, operator-learning models are generally trained for a fixed family of \acp{PDE} and require paired inputs and solution trajectories. A new \ac{PDE} therefore requires new solution data and model retraining.

A further challenge when using machine learning methods is preserving physical structure in the governing equation. Standard learned solution maps do not generally preserve structural properties such as dissipation, conservation, symmetry, or incompressibility. Structure-preserving methods encode this structure through Hamiltonian, Lagrangian, port-Hamiltonian, or metriplectic formulations~\cite{greydanus2019hamiltonian,cranmer2020lagrangian,desai2021port,sosanya2022dissipative,zhang2022gfinns,eidnes2024pseudo}, energetic variational discretizations~\cite{hu2024energetic}, energy-dissipative operator networks~\cite{zhang2024energy}, and structure-preserving operator learning~\cite{bouziani2024structure}. LegONet~\cite{zhang2026legonet} constructs \ac{PDE} solvers from modular structure-preserving operator blocks trained without solution trajectories and demonstrates that reusable blocks solve several \ac{PDE} systems without retraining. However, LegONet uses deterministic blocks that require the full coefficient field of every physical mechanism and therefore cannot handle incomplete coefficient observations. Classical numerical methods share the same limitation, since the discrete operators are assembled from known coefficient fields.

Sparse and noisy coefficient observations therefore require a probabilistic representation of operator blocks. 
In this context, diffusion models offer a framework for generating samples conditioned on available observations~\cite{song2021score,karras2022elucidating}. Diffusion models have been applied to molecular and protein conformations~\cite{liu2023backdiff,liu2024unbiasing,liu2024exendiff,bai2026se3} and extended to discrete data~\cite{wang2026generalized} and few-step sampling~\cite{zheng2026ultrafast,wu2026diffinstruct}. For \acp{PDE}, DiffusionPDE~\cite{huang2024diffusionpde} and related methods~\cite{kong2026ultra,mollaali2026padam,liu2026dilo} generate solution fields from partial observations. A generated solution remains tied to the initial condition and forcing used during generation and provides no structural guarantee.

In this work, we develop Lego-Diffusion, which generates operator blocks in a Galerkin discretization rather than solution fields. The framework addresses (i) incomplete coefficient observations, (ii) predictions at arbitrary target times, and (iii) prediction across diverse PDE systems through the assembly of reusable operator blocks.
During offline training, Lego-Diffusion trains one conditional diffusion model per operator block. 
The model learns the mapping from incomplete coefficient observations to operator blocks. Each training pair consists of sparse, noisy observations of a coefficient field and the exact operator block of the same field, and training does not require solution trajectories. 
To preserve physical structure, Lego-Diffusion parameterizes each generated block according to the structure of the corresponding operator. 
The block of a dissipative operator is generated as a symmetric positive definite matrix, the block of a conservative operator as a skew-symmetric matrix, and the block of an operator that is neither dissipative nor conservative without constraint.
During online prediction, the trained generators sample operator blocks from new coefficient observations.
The blocks share a common mass matrix because all blocks are constructed on the same Galerkin trial space.
Lego-Diffusion can therefore combine sampled blocks into new multiphysics systems without retraining. Time integration from arbitrary initial conditions and forcing terms produces an ensemble of solution trajectories at arbitrary target times. 
This ensemble provides prediction intervals, calibrated by split conformal prediction. 
The structure-preserving parameterizations further yield discrete energy estimates and rollout-error bounds in terms of block errors.

The main contributions of this work are as follows:
\begin{enumerate}
    \item \textbf{Generation of operator blocks.} Lego-Diffusion infers operator blocks in a Galerkin discretization from incomplete coefficient observations. Conditional diffusion models learn the mapping from incomplete coefficient observations to operator blocks, using pairs of observations and the exact blocks of the observed coefficient fields, without solution trajectories.

    \item \textbf{Reuse and multiphysics assembly.} Trained block generators are reused across initial conditions and forcing terms. Blocks from separate generators can be assembled into new multiphysics systems without retraining.

    \item \textbf{Uncertainty quantification.} Sampling operator blocks and integrating the assembled systems propagates uncertainty to solution trajectories. Split conformal prediction calibrates prediction intervals from the solution ensemble.

    \item \textbf{Structure preservation.} Structure-preserving parameterizations constrain the generated block of a dissipative operator to be symmetric positive definite and the generated block of a conservative operator to be skew-symmetric. For assemblies of dissipative and conservative blocks, the parameterizations yield discrete energy estimates and rollout-error bounds in terms of block errors.
\end{enumerate}

Section~\ref{Sec:preliminaries} introduces the conditional diffusion model used for block generation. Section~\ref{Sec:method} presents the general Lego-Diffusion framework. Section~\ref{Sec:numerical_experiments} evaluates the framework on two- and three-dimensional linear problems with dissipative and conservative blocks, a porous medium equation with an unstructured drift block and a nonlinear term, and forced Navier--Stokes equations with generated forcing. Section~\ref{Sec:conclusion} concludes the paper. \ref{app:theory} provides the energy and error analysis, and \ref{app:details} gives the experimental details.

\section{Preliminaries: conditional elucidated diffusion models}
\label{Sec:preliminaries}

To generate operator blocks, Lego-Diffusion uses the conditional form of the \ac{EDM} of Karras et al.~\cite{karras2022elucidating}. This section summarizes the components used in Sec.~\ref{Sec:method}. Derivations and further details are given in~\cite{vincent2011connection,song2021score,karras2022elucidating}. Throughout, $\mathbf z_0\in\R^d$ denotes a clean data vector. In Sec.~\ref{Sec:method}, $\mathbf z_0$ becomes the coordinate vector of one operator block. The noise level $\sigma$ is an auxiliary variable and is unrelated to the physical time of the \ac{PDE}.

\subsection{Elucidated diffusion models}
\label{Sec:edm}

As a first step, an \ac{EDM} corrupts a sample of the data distribution $p_0$ on $\R^d$ by Gaussian noise of standard deviation $\sigma>0$,
\begin{equation}
 \mathbf z_\sigma:=\mathbf z_0+\sigma\boldsymbol\epsilon,
 \qquad
 \mathbf z_0\sim p_0,
 \qquad
 \boldsymbol\epsilon\sim\mathcal N(\mathbf 0,\mathbf I_d).
 \label{eq:edm_corruption}
\end{equation}
The density $p_\sigma$ of $\mathbf z_\sigma$ is $p_0$ smoothed by a Gaussian kernel of width $\sigma$. The density $p_\sigma$ approaches $p_0$ as $\sigma\to0$ and is close to $\mathcal N(\mathbf 0,\sigma^2\mathbf I_d)$ when $\sigma$ is much larger than the spread of the data. A sample of $p_0$ is generated by drawing a Gaussian sample at a large noise level $\sigma_{\max}$ and removing the noise gradually.

To reverse the corruption, the noise is removed with a denoiser $D_\theta(\mathbf z,\sigma)$, a neural network that estimates $\mathbf z_0$ from $\mathbf z_\sigma=\mathbf z$. The denoiser $D_\theta$ is trained with the loss
\begin{equation}
 \mathcal L_{\mathrm{EDM}}(\theta):=
 \E_{\mathbf z_0,\sigma,\boldsymbol\epsilon}
 \Bigl[\lambda(\sigma)
 \bigl\|D_\theta(\mathbf z_0+\sigma\boldsymbol\epsilon,\sigma)-\mathbf z_0\bigr\|_2^2\Bigr],
 \qquad \ln\sigma\sim\mathcal N(P_{\rm mean},P_{\rm std}^2),
 \label{eq:edm_objective}
\end{equation}
where $\lambda(\sigma)>0$ is a weight given below~\cite{vincent2011connection,karras2022elucidating}. At every noise level, the minimizer is the posterior mean $D^*(\mathbf z,\sigma)=\E[\mathbf z_0\mid\mathbf z_\sigma=\mathbf z]$, and Tweedie's formula~\cite{song2021score,karras2022elucidating} expresses the score of the smoothed density through $D^*$,
\begin{equation}
 \nabla_{\mathbf z}\log p_\sigma(\mathbf z)=\frac{D^*(\mathbf z,\sigma)-\mathbf z}{\sigma^2}.
 \label{eq:edm_score}
\end{equation}
The score determines how a sample moves as $\sigma$ decreases so that the sample remains distributed according to $p_\sigma$. Replacing $D^*$ by the trained denoiser gives the probability flow \ac{ODE}~\cite{song2021score,karras2022elucidating}
\begin{equation}
 \frac{d\mathbf z}{d\sigma}=\frac{\mathbf z-D_\theta(\mathbf z,\sigma)}{\sigma},
 \label{eq:edm_flow}
\end{equation}
which is integrated from $\sigma_{\max}$ down to zero, starting from $\mathbf z\sim\mathcal N(\mathbf 0,\sigma_{\max}^2\mathbf I_d)$~\cite{song2021score}.

In practice, following~\cite{karras2022elucidating}, Eq.~\eqref{eq:edm_flow} is integrated by Heun's second order method on $N$ decreasing noise levels $\sigma_0>\cdots>\sigma_{N-1}>\sigma_N=0$ that are concentrated at small $\sigma$. A sample costs $2N-1$ evaluations of the denoiser, and the samples differ only through the initial draw $\mathbf z^{(0)}\sim\mathcal N(\mathbf 0,\sigma_0^2\mathbf I_d)$.

Finally, the network is preconditioned so that the network input and the network target have unit variance at every noise level. For data coordinates with zero mean and variance $\sigma_d^2$, the standard deviation of a coordinate of $\mathbf z_\sigma$ is $s_\sigma:=\sqrt{\sigma^2+\sigma_d^2}$, and the denoiser is written as
\begin{equation}
 D_\theta(\mathbf z,\sigma)=\frac{\sigma_d^2}{s_\sigma^2}\,\mathbf z
 +\frac{\sigma\sigma_d}{s_\sigma}\,
 F_\theta\Bigl(\frac{\mathbf z}{s_\sigma},\,\tfrac14\ln\sigma\Bigr),
 \label{eq:edm_preconditioner}
\end{equation}
where $F_\theta$ is the network. The first term is the best linear estimate of $\mathbf z_0$ from $\mathbf z_\sigma$, and $\sigma\sigma_d/s_\sigma$ is the standard deviation of the error of the linear estimate, so that $F_\theta$ predicts a correction of unit scale. The weight
\begin{equation}
 \lambda(\sigma)=\frac{s_\sigma^2}{\sigma^2\sigma_d^2}
 \label{eq:edm_coefficients}
\end{equation}
then turns the loss~\eqref{eq:edm_objective} into a mean squared error of $F_\theta$ against a target of unit variance~\cite{karras2022elucidating}.

\subsection{Conditional elucidated diffusion models}
\label{Sec:conditional_edm}

To sample from the conditional law $p_0(\cdot\mid\mathbf c)$ of $\mathbf z_0$ given an observation $\mathbf c$, the network receives $\mathbf c$ as an additional input, $D_\theta(\mathbf z,\sigma,\mathbf c)$, and is trained on pairs $(\mathbf z_0,\mathbf c)$ drawn together with the loss
\begin{equation}
 \mathcal L_{\mathrm{cEDM}}(\theta):=
 \E_{(\mathbf z_0,\mathbf c),\sigma,\boldsymbol\epsilon}
 \Bigl[\lambda(\sigma)
 \bigl\|D_\theta(\mathbf z_0+\sigma\boldsymbol\epsilon,\sigma,\mathbf c)-\mathbf z_0\bigr\|_2^2\Bigr].
 \label{eq:cedm_objective}
\end{equation}
The minimizer is the conditional posterior mean $\E[\mathbf z_0\mid\mathbf z_\sigma=\mathbf z,\mathbf c]$, and a conditional sample is generated by integrating Eq.~\eqref{eq:edm_flow} with $D_\theta(\mathbf z,\sigma,\mathbf c)$ and the same $\mathbf c$ at every noise level. Training requires paired samples but no evaluation of a conditional density.

\section{Proposed method: Lego-Diffusion}
\label{Sec:method}

In this section, we develop Lego-Diffusion to address (i) incomplete coefficient observations, (ii) predictions at arbitrary target times, and (iii) prediction across diverse PDE systems through reusable operator blocks. Rather than generating solution fields, Lego-Diffusion learns distributions of operator blocks in a Galerkin discretization from incomplete coefficient observations. Training uses pairs of coefficient observations and the exact blocks of the observed fields and requires no solution trajectories.
During prediction, generators sample blocks from new observations. A common mass matrix allows block assembly into new multiphysics systems without retraining, and standard time integrators evolve the systems from arbitrary initial conditions and forcing terms.
Section~\ref{Sec:galerkin} introduces the Galerkin discretization and operator blocks. Sections~\ref{Sec:coordinates}, \ref{Sec:assembly}, and \ref{Sec:calibration} present structure-preserving generation, block assembly, and prediction-interval calibration. Figure~\ref{fig:overview} summarizes the workflow.

\begin{figure}[!htbp]
\centering
\includegraphics[width=\linewidth]{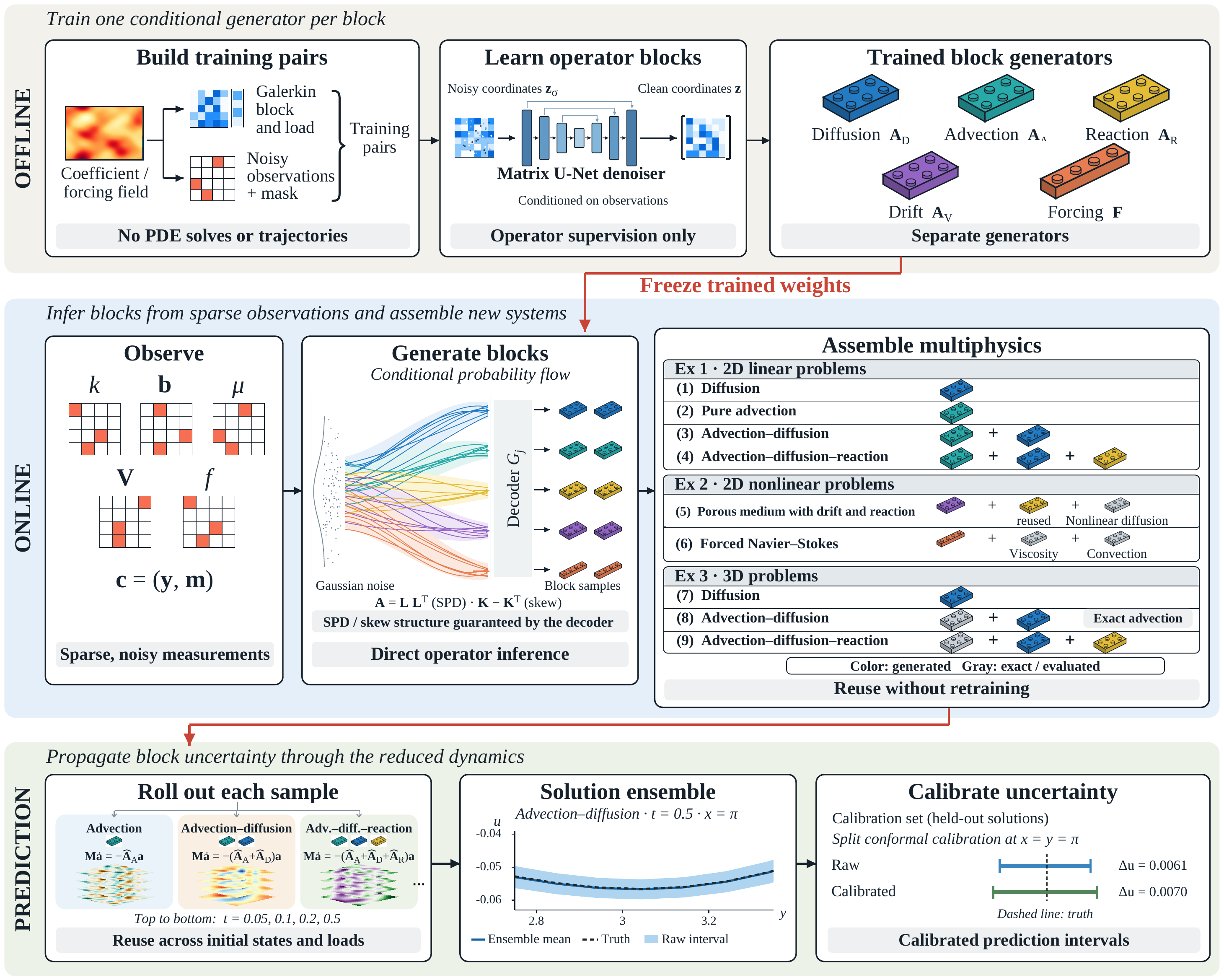}
\caption{\textbf{Overview of Lego-Diffusion.} Offline, one conditional diffusion model per operator block learns the mapping from sparse noisy observations of a coefficient field to the block, trained on pairs of observations and exact blocks without solution trajectories. Online, generated blocks (colored) are assembled with exact blocks and state-dependent terms (gray), integrated in time, and summarized by the ensemble mean and calibrated intervals.}
\label{fig:overview}
\end{figure}

\subsection{Galerkin discretization and operator blocks}
\label{Sec:galerkin}

Throughout this section, \(\Omega\subset\mathbb{R}^d\) denotes a periodic domain, and we consider evolution equations of the form
\begin{equation}
 \partial_t u+\sum_{j\in\mathcal K}\mathcal L_j(u;\xi_j)+\mathcal P(u)=f,
 \qquad \mathbf x\in\Omega,\qquad t\in(0,T],
 \label{eq:pde}
\end{equation}
with initial condition \(u(\cdot,0)=u_0\). Each index \(j\) of the set \(\mathcal K\) stands for one physical mechanism, whose term \(\mathcal L_j(u;\xi_j)\) depends on a coefficient field \(\xi_j\) and is linear in \(u\) for a fixed \(\xi_j\). The term \(\mathcal P(u)\) collects the remaining terms evaluated from the state, and \(f\) denotes a forcing field. In Eq.~\eqref{eq:pde}, the coefficient field and the state enter each term \(\mathcal L_j(u;\xi_j)\) together, and only the Galerkin discretization below separates the two.

For example, the terms of Eq.~\eqref{eq:pde} include diffusion, advection by an incompressible velocity, reaction, drift by a possibly compressible velocity, the nonlinear diffusion of the porous medium equation, and the convection of the Navier--Stokes equations in vorticity form,
\begin{equation}
 \begin{aligned}
 \mathcal L_D(u;k)&=-\nabla\cdot(k\nabla u),&\qquad
 \mathcal L_A(u;\mathbf b)&=\mathbf b\cdot\nabla u,\\
 \mathcal L_R(u;\mu)&=\mu u,&\qquad
 \mathcal L_V(u;\mathbf V)&=\nabla\cdot(\mathbf V u),\\
 \mathcal P_{\rm PME}(u)&=-\Delta(u^2),&\qquad
 \mathcal P_{\rm NS}(\omega)&=\mathbf u\cdot\nabla\omega,
 \end{aligned}
 \label{eq:mechanisms}
\end{equation}
where \(k\ge k_{\min}>0\), \(\nabla\cdot\mathbf b=0\), \(\mu\ge0\), and \(\mathbf u\) is the velocity recovered from the vorticity \(\omega\). In the forced Navier--Stokes equations, the forcing \(f\) may also be unknown.

To discretize Eq.~\eqref{eq:pde}, let the trial space \(V_r=\operatorname{span}\{\phi_1,\ldots,\phi_r\}\subset H^1_{\rm per}(\Omega)\) be spanned by linearly independent real basis functions~\cite{canuto2006spectral,shen2011spectral}, and approximate the solution by \(u_r(\mathbf x,t)=\sum_{m=1}^r a_m(t)\phi_m(\mathbf x)\). Testing Eq.~\eqref{eq:pde} with \(\phi_i\) and using the linearity of \(\mathcal L_j\) in the state gives
\begin{equation}
 \int_\Omega\phi_i\,\mathcal L_j(u_r;\xi_j)\,d\mathbf x
 =\sum_{m=1}^r\Bigl(\int_\Omega\phi_i\,\mathcal L_j(\phi_m;\xi_j)\,d\mathbf x\Bigr)a_m
 =\bigl(\mathbf A_j(\xi_j)\,\mathbf a\bigr)_i,
 \label{eq:blockdef}
\end{equation}
where the integrals of second-order and divergence terms are understood after integration by parts. The Galerkin system then reads
\begin{equation}
 \mathbf M\dot{\mathbf a}+\sum_{j\in\mathcal K}\mathbf A_j(\xi_j)\,\mathbf a+\mathbf N_r(\mathbf a)=\mathbf F,
 \label{eq:galerkin}
\end{equation}
with \(M_{im}:=\int_\Omega\phi_i\phi_m\,d\mathbf x\), \(F_i:=\int_\Omega f\phi_i\,d\mathbf x\), and \((\mathbf N_r(\mathbf a))_i:=\int_\Omega\phi_i\,\mathcal P(u_r)\,d\mathbf x\).

We call the matrix \(\mathbf A_j(\xi_j)\) an \emph{operator block}, or simply a block, and call \(\mathbf F\) the load. In contrast to the term \(\mathcal L_j(u;\xi_j)\) of Eq.~\eqref{eq:pde}, the product \(\mathbf A_j(\xi_j)\,\mathbf a\) in Eq.~\eqref{eq:galerkin} separates the coefficient from the state: the block depends only on the field \(\xi_j\) and the basis, and the state enters only through \(\mathbf a\). Lego-Diffusion therefore learns each block separately from observations of the associated field, whereas the mass matrix \(\mathbf M\) depends only on the basis and is known exactly. For the examples of Eq.~\eqref{eq:mechanisms}, Eq.~\eqref{eq:blockdef} and the definitions of \(\mathbf N_r\) and \(\mathbf F\) give
\begin{equation}
\begin{aligned}
 (A_D)_{im}&=\int_\Omega k\nabla\phi_i\cdot\nabla\phi_m\,d\mathbf x, &
 (A_A)_{im}&=\int_\Omega\phi_i\,\mathbf b\cdot\nabla\phi_m\,d\mathbf x,\\
 (A_R)_{im}&=\int_\Omega\mu\,\phi_i\phi_m\,d\mathbf x, &
 (A_V)_{im}&=-\int_\Omega\nabla\phi_i\cdot\mathbf V\phi_m\,d\mathbf x,\\
 (\mathbf N_r^{\rm PME}(\mathbf a))_i&=\int_\Omega\nabla\phi_i\cdot\nabla(u_r^2)\,d\mathbf x, &
 F_i&=\int_\Omega f\phi_i\,d\mathbf x,
\end{aligned}
 \label{eq:blocks}
\end{equation}
where the subscripts \(D\), \(A\), \(R\), and \(V\) denote diffusion, advection, reaction, and drift, with the fields \(\xi_D=k\), \(\xi_A=\mathbf b\), \(\xi_R=\mu\), and \(\xi_V=\mathbf V\). The nonlinear term of the porous medium equation is evaluated from the state, and the forcing of the Navier--Stokes equations enters through the load, denoted by the subscript \(F\) with \(\xi_F=f\).

In addition, each block inherits the symmetry and the sign of the bilinear form of \(\mathcal L_j\). We call a symmetric positive semidefinite block dissipative, a skew symmetric block conservative, and any other block unstructured, with the index sets \(\mathcal K_{\rm d}\), \(\mathcal K_{\rm c}\), and \(\mathcal K_{\rm u}\). Among the examples of Eq.~\eqref{eq:mechanisms}, \(D,R\in\mathcal K_{\rm d}\), with positive definite blocks on a trial space without the constant mode and for \(\mu>0\), \(A\in\mathcal K_{\rm c}\) by integration by parts with \(\nabla\cdot\mathbf b=0\), and \(V\in\mathcal K_{\rm u}\).

For the time integration of Eq.~\eqref{eq:galerkin} with a fixed step \(h\), denoted \(\Delta t\) in Sec.~\ref{Sec:numerical_experiments}, let \(\mathbf A\) be the sum of the linear blocks. Backward Euler and, for an assembly of conservative blocks only, implicit midpoint read
\begin{equation}
 (\mathbf M+h\mathbf A)\mathbf a_{n+1}+h\mathbf N_r(\mathbf a_{n+1})=\mathbf M\mathbf a_n+h\mathbf F,
 \qquad
 \bigl(\mathbf M+\tfrac h2\mathbf A\bigr)\mathbf a_{n+1}=\bigl(\mathbf M-\tfrac h2\mathbf A\bigr)\mathbf a_n .
 \label{eq:timestep}
\end{equation}
In the mass norm \(\normM{\mathbf v}:=(\mathbf v^\top\mathbf M\mathbf v)^{1/2}\), with \(\|u_r\|_{L^2(\Omega)}=\normM{\mathbf a}\) and the mass scaled matrix \(\widetilde{\mathbf A}:=\mathbf M^{-1/2}\mathbf A\mathbf M^{-1/2}\), backward Euler is a contraction when the symmetric part of \(\mathbf A\) is positive semidefinite, and implicit midpoint conserves \(\frac12\normM{\mathbf a}^2\) when \(\mathbf A\) is skew symmetric (\ref{app:theory})~\cite{hairer2006structure,sanz2018numerical}. In the experiments, backward Euler is used for assemblies with dissipative blocks, with Newton's method for the porous medium term, implicit midpoint for pure advection, and the explicit fourth order Runge--Kutta method for the Navier--Stokes equations. Since the blocks do not depend on time, the matrix of a linear system is factorized once.

As an exemplary system, we use the \ac{ADR} equation
\begin{equation}
 \partial_t u+\mathbf b\cdot\nabla u+\mu u=\nabla\cdot(k\nabla u),\qquad \mathbf x\in\Omega=[0,2\pi)^d,\qquad t\in(0,T],
 \label{eq:exp_adr}
\end{equation}
with unknown \(k\), \(\mathbf b\), and \(\mu\), that is, Eq.~\eqref{eq:pde} with \(\mathcal K=\{D,A,R\}\), \(\mathcal P=0\), and \(f=0\), two dissipative blocks, and one conservative block. Section~\ref{Sec:2d} reports the results, and Secs.~\ref{Sec:ex6} and~\ref{Sec:ex7} apply the same steps to the porous medium and Navier--Stokes equations. For a new problem instance, the coefficient fields are observed only at a few sensors, so that the blocks are generated from the observations, as described next.

\subsection{Structure-preserving generative operators}
\label{Sec:coordinates}

Each generator is conditioned on the observation of one coefficient field $\xi$, that is, noisy values of $\xi$ at the sensor locations of a grid $\{\mathbf x_q\}_{q=1}^Q$, componentwise for a vector field,
\begin{equation}
 \mathbf c=(\mathbf y,\mathbf m),\qquad
 y_q=m_q\bigl(\xi(\mathbf x_q)+\eta_q\bigr),\qquad
 \eta_q\overset{\mathrm{iid}}{\sim}
 \mathcal N\bigl(0,\sigma_{\mathrm{obs}}^2\bigr),
 \label{eq:condition}
\end{equation}
where the binary mask $\mathbf m$ marks the sensors and is drawn independently of $\xi$. The generator of block $j$ learns the law of $\mathbf A_j(\xi_j)$ under the posterior $\xi_j\sim\pi_j(\cdot\mid\mathbf c_j)$. Training pairs are obtained by drawing a field from the prior $\pi_j$, computing the block by Eq.~\eqref{eq:blockdef}, and simulating an observation of the same field, so that no solution trajectory is needed.

Since the conditional \ac{EDM} of Sec.~\ref{Sec:preliminaries} produces unconstrained vectors, each block is generated in coordinates $\mathbf z_j$ that a decoder $\mathcal G_j$ maps to a matrix with the required structure. The encoder $\mathcal E_j$ collects the coordinates from a block, so that $\mathcal G_j(\mathcal E_j(\mathbf A_j))=\mathbf A_j$.

\begin{definition}[Structural coordinates]
\label{def:coordinates}
\begin{enumerate}
\item \textbf{Dissipative blocks} ($j\in\mathcal K_{\rm d}$). The block $\mathbf A_j$ is assumed to be positive definite on the chosen trial space, as for the diffusion and reaction blocks of Sec.~\ref{Sec:galerkin}, so that the Cholesky factor has a positive diagonal. The coordinates are the strictly lower entries and the logarithms of the diagonal entries of the Cholesky factor $\mathbf L_j$ of $\mathbf A_j$, and
\begin{equation}
 [\mathbf L_j(\mathbf z_j)]_{pq}:=\begin{cases}
 (\mathbf z_j)_{pq},&p>q,\\
 \exp((\mathbf z_j)_{pp}),&p=q,\\
 0,&p<q,
 \end{cases}
 \qquad \mathcal G_j(\mathbf z_j):=\mathbf L_j(\mathbf z_j)\mathbf L_j(\mathbf z_j)^\top.
 \label{eq:spddecoder}
\end{equation}
\item \textbf{Conservative blocks} ($j\in\mathcal K_{\rm c}$). The coordinates are the strictly lower entries of $\mathbf A_j$, and with the strictly lower triangular matrix $\mathbf K(\mathbf z_j)$,
\begin{equation}
 \mathcal G_j(\mathbf z_j):=\mathbf K(\mathbf z_j)-\mathbf K(\mathbf z_j)^\top.
 \label{eq:skewdecoder}
\end{equation}
\item \textbf{Unstructured blocks and loads} ($j\in\mathcal K_{\rm u}$, and $j=F$). The coordinates are the entries of $\mathbf A_j$ that do not vanish identically, and $\mathbf z_F:=\mathbf M^{-1}\mathbf F$.
\end{enumerate}
\end{definition}

\begin{proposition}[Admissibility]
\label{prop:admissible}
For every coordinate vector, $\mathcal G_j(\mathbf z_j)$ is \ac{SPD} for $j\in\mathcal K_{\rm d}$, and $\mathcal G_j(\mathbf z_j)^\top=-\mathcal G_j(\mathbf z_j)$ for $j\in\mathcal K_{\rm c}$. Arithmetic averages of decoded samples remain \ac{SPD} or skew symmetric, respectively.
\end{proposition}
\begin{proof}
For $\mathbf v\ne\mathbf 0$, $\mathbf v^\top\mathbf L_j\mathbf L_j^\top\mathbf v=\|\mathbf L_j^\top\mathbf v\|_2^2>0$, since $\mathbf L_j(\mathbf z_j)$ is triangular with a positive diagonal. Equation~\eqref{eq:skewdecoder} is skew symmetric by construction, and both properties are preserved by averaging.
\end{proof}

Consequently, every generated sample of a dissipative or conservative block dissipates or conserves energy in the same way as the exact block, regardless of the accuracy of the generator. The energy change caused by a sample of an unstructured block has no guaranteed sign. The generator of block $j$ is the conditional \ac{EDM} of Sec.~\ref{Sec:conditional_edm} for $\mathbf z_j$ given $\mathbf c_j$, with the coordinates standardized by the training mean $\bar{\mathbf z}_j$ and standard deviation $\mathbf s_j$, so that $\sigma_d=1$. With $\mathcal S_{\theta_j}(\mathbf z^{(0)};\mathbf c_j)$ the output of the Heun sampler of Sec.~\ref{Sec:edm} from $\mathbf z^{(0)}\sim\mathcal N(\mathbf 0,\sigma_0^2\mathbf I)$, a generated block is
\begin{equation}
 \widehat{\mathbf A}_j=\mathcal G_j\bigl(\bar{\mathbf z}_j+\mathbf s_j\odot\mathcal S_{\theta_j}(\mathbf z^{(0)};\mathbf c_j)\bigr),
 \label{eq:generator}
\end{equation}
where $\odot$ is the entrywise product. Since the decoder is nonlinear, a small error in the coordinates does not imply a small error of the block, and the denoising loss is therefore augmented by the relative error of the decoded block,
\begin{equation}
 \mathcal L_{\mathrm{total}}:=\mathcal L_{\mathrm{cEDM}}+\lambda_{\rm task}\,
 \E\left[\omega(\sigma)
 \frac{\bigl\|\mathcal G_j\bigl(\bar{\mathbf z}_j+\mathbf s_j\odot D_\theta(\mathbf z_\sigma,\sigma,\mathbf c_j)\bigr)-\mathbf A_j(\xi_j)\bigr\|_F^2}
 {\|\mathbf A_j(\xi_j)\|_F^2}\right],
 \label{eq:task_loss}
\end{equation}
where $\omega(\sigma)=\sigma_d^2/(\sigma^2+\sigma_d^2)$ emphasizes small noise levels and $\lambda_{\rm task}\ge0$ is a weight. After training, $S$ independent initial noises give $S$ block samples $\widehat{\mathbf A}_j^{(l)}$, and the solutions $u_r^{(l)}$ of the assembled samples give the ensemble mean and variance
\begin{equation}
 \bar u_r:=\frac1S\sum_{l=1}^Su_r^{(l)},\qquad
 \operatorname{Var}_S[u_r]:=\frac1{S-1}\sum_{l=1}^S\bigl(u_r^{(l)}-\bar u_r\bigr)^2 ,
 \label{eq:ensemble}
\end{equation}
where $\bar u_r$ is the point prediction reported in Sec.~\ref{Sec:numerical_experiments}.

\subsection{Assembly of operator blocks}
\label{Sec:assembly}

So far, each generator is trained on a single block, whereas a multiphysics problem needs several blocks at once, possibly in combinations that were never seen during training. Since all blocks share the trial space $V_r$ and the mass matrix $\mathbf M$, generated blocks and blocks assembled exactly from known coefficients can simply be added. With weights $\gamma_j\ge0$ for $j\in\mathcal K_{\rm d}$ and $\gamma_j\in\R$ otherwise, which scale the strength of each mechanism, the assembled operator and the system integrated online are
\begin{equation}
 \widehat{\mathbf A}_\gamma:=\sum_{j\in\mathcal K}\gamma_j\widehat{\mathbf A}_j,
 \qquad
 \mathbf M\dot{\mathbf a}+\widehat{\mathbf A}_\gamma\mathbf a+\mathbf N_r(\mathbf a)=\widehat{\mathbf F},
 \label{eq:assembly}
\end{equation}
where each $\widehat{\mathbf A}_j$ is a generated block or a block assembled exactly from a known coefficient, $\widehat{\mathbf F}$ is a generated or exact load, and terms absent from a problem are set to zero. The unknown blocks of one instance are sampled independently, each from the observation of the corresponding field. Independent sampling represents the joint posterior of the blocks if the blocks are conditionally independent given the observations, which holds when the coefficient fields are independent under the prior and each observation depends only on the corresponding field, as in the experiments of Sec.~\ref{Sec:numerical_experiments}.

\begin{proposition}[Assembly]
\label{prop:assembly}
For admissible blocks and $\mathcal K_{\rm u}=\emptyset$, the symmetric part of $\widehat{\mathbf A}_\gamma$ is $\sum_{j\in\mathcal K_{\rm d}}\gamma_j\widehat{\mathbf A}_j\succeq0$, and the skew symmetric part is $\sum_{j\in\mathcal K_{\rm c}}\gamma_j\widehat{\mathbf A}_j$.
\end{proposition}
\begin{proof}
The conservative blocks drop out of the symmetric part $\frac12(\widehat{\mathbf A}_\gamma+\widehat{\mathbf A}_\gamma^\top)$ by skew symmetry, and nonnegative combinations of the dissipative blocks remain symmetric positive semidefinite.
\end{proof}

As a consequence of Proposition~\ref{prop:assembly}, an assembled operator without unstructured blocks inherits the energy properties of \ref{app:theory}. Moreover, for a linear system without forcing, that is, with $\mathcal K_{\rm u}=\emptyset$, $\mathbf N_r=\mathbf 0$, and $\widehat{\mathbf F}=\mathbf 0$ in Eq.~\eqref{eq:assembly}, the rollout error is controlled by the errors of the individual blocks: with $\delta_j:=\|\widetilde{\widehat{\mathbf A}}_j-\widetilde{\mathbf A}_j\|_2$ the error of block $j$, and $\widehat{\mathbf a}_n$ and $\mathbf a_n$ the backward Euler rollouts of the generated and the exact assembly from the same initial state, Theorem~\ref{thm:error} and Corollary~\ref{cor:blocks} give
\begin{equation}
 \frac{\normM{\widehat{\mathbf a}_n-\mathbf a_n}}{\normM{\mathbf a_0}}
 \le t_n\sum_{j\in\mathcal K}|\gamma_j|\,\delta_j,\qquad t_n=nh,
 \label{eq:rollout_summary}
\end{equation}
and Corollary~\ref{cor:midpoint} gives the same linear bound for implicit midpoint and an assembly of conservative blocks. Assembly and time integration therefore amplify block errors at most linearly in time, so that the accuracy of the prediction is controlled by the accuracy of the blocks.

In the exemplary system, the advection--diffusion equation is assembled with $\gamma_D=\gamma_A=1$ and $\gamma_R=0$, and the \ac{ADR} equation~\eqref{eq:exp_adr} with $\gamma_D=\gamma_A=\gamma_R=1$. In both cases, the symmetric part of every sample consists of the generated diffusion block and, for the \ac{ADR} equation, the generated reaction block, so that backward Euler is a contraction for any transport velocity, although neither generator was trained on the combination.

\begin{algorithm}[!htb]
\caption{Offline procedure: training of the generator for one block $j$}
\label{alg:offline}
\KwRequire{Coefficient prior $\pi_j$; sensor model~\eqref{eq:condition}; basis $\{\phi_i\}_{i=1}^r$; numbers of training and validation pairs $N_{\rm train}$ and $N_{\rm val}$.}
\KwEnsure{Conditional denoiser $D_{\theta_j}$ and the coordinate statistics $(\bar{\mathbf z}_j,\mathbf s_j)$.}
\tcp{Step 1: training pairs, without PDE solves or trajectories}
\For{$n=1,\ldots,N_{\rm train}+N_{\rm val}$}{
    Sample a coefficient field $\xi_j^{(n)}\sim\pi_j$\;
    Assemble the block $\mathbf A_j(\xi_j^{(n)})$, or the load $\mathbf F(\xi_j^{(n)})$ \tcp*[r]{Galerkin integrals~\eqref{eq:blockdef}}
    Draw sensor locations and noise, and form the observation $\mathbf c_j^{(n)}$ \tcp*[r]{sensor model~\eqref{eq:condition}}
    Encode the block, $\mathbf z_j^{(n)}=\mathcal E_j(\mathbf A_j(\xi_j^{(n)}))$ \tcp*[r]{coordinates, Definition~\ref{def:coordinates}}
}
Compute $(\bar{\mathbf z}_j,\mathbf s_j)$ on the training pairs and standardize all coordinates\;
\tcp{Step 2: conditional denoiser training}
\While{the number of epochs is not reached}{
    Sample a minibatch $\mathcal B$ of training pairs $(\mathbf z_j,\mathbf c_j)$\;
    Draw noise levels $\ln\sigma\sim\mathcal N(P_{\rm mean},P_{\rm std}^2)$ and $\boldsymbol\epsilon\sim\mathcal N(\mathbf 0,\mathbf I_{d_j})$, and set $\mathbf z_\sigma=\mathbf z_j+\sigma\boldsymbol\epsilon$\;
    Denoise, $D_{\theta_j}(\mathbf z_\sigma,\sigma,\mathbf c_j)$ \tcp*[r]{preconditioning~\eqref{eq:edm_preconditioner}--\eqref{eq:edm_coefficients}}
    Evaluate $\mathcal L_{\mathrm{total}}$ on $\mathcal B$ \tcp*[r]{losses~\eqref{eq:cedm_objective},~\eqref{eq:task_loss}}
    Update $\theta_j$ by a gradient step, and update the exponential moving average of $\theta_j$\;
    Periodically generate blocks for the validation observations and keep the weights with the smallest relative block error\;
}
\Return $D_{\theta_j}$ and $(\bar{\mathbf z}_j,\mathbf s_j)$\;
\end{algorithm}

\begin{algorithm}[!htb]
\caption{Online procedure: generation, assembly, and time integration}
\label{alg:online}
\KwRequire{Trained denoisers $\{D_{\theta_j}\}_{j\in\mathcal J}$ of the unknown blocks $\mathcal J$ and the observations $\{\mathbf c_j\}_{j\in\mathcal J}$; exactly known blocks and nonlinear term; weights $\gamma$; initial state $\mathbf a_0$; time step $h$ and number of steps $N_t$; number of samples $S$.}
\KwEnsure{Solution samples $\{u_r^{(l)}\}_{l=1}^S$, the ensemble mean and variance, and optionally calibrated intervals.}
\For{$l=1,\ldots,S$}{
    \tcp{Step 1: generate one sample of every unknown block}
    \ForEach{$j\in\mathcal J$}{
        Draw $\mathbf z^{(0)}\sim\mathcal N(\mathbf 0,\sigma_0^2\mathbf I_{d_j})$\;
        \For{$i=0,\ldots,N-1$}{
            Heun step from $\sigma_i$ to $\sigma_{i+1}$, with $\mathbf c_j$ held fixed \tcp*[r]{Heun sampler, Sec.~\ref{Sec:edm}}
        }
        Undo the standardization and decode, $\widehat{\mathbf A}_j^{(l)}=\mathcal G_j(\bar{\mathbf z}_j+\mathbf s_j\odot\mathbf z^{(N)})$ \tcp*[r]{generator~\eqref{eq:generator}}
    }
    \tcp{Step 2: assemble the generated and exact blocks}
    Form the Galerkin system with $\widehat{\mathbf A}^{(l)}:=\widehat{\mathbf A}_\gamma^{(l)}$ \tcp*[r]{assembly~\eqref{eq:assembly}}
    \tcp{Step 3: integrate in time, with one factorization for all steps of a linear system}
    Factorize $\mathbf M+h\widehat{\mathbf A}^{(l)}$ (or $\mathbf M+\frac h2\widehat{\mathbf A}^{(l)}$ for implicit midpoint)\;
    \For{$n=0,\ldots,N_t-1$}{
        Compute $\mathbf a_{n+1}^{(l)}$ from $\mathbf a_n^{(l)}$ \tcp*[r]{time step~\eqref{eq:timestep}}
    }
    Reconstruct $u_{r,n}^{(l)}=\sum_{i=1}^r(\mathbf a_n^{(l)})_i\phi_i$ at the output times\;
}
\tcp{Step 4: statistics of the $S$ solutions}
Compute the ensemble mean and variance \tcp*[r]{ensemble statistics~\eqref{eq:ensemble}}
Optionally, compute the calibrated intervals \tcp*[r]{conformal set~\eqref{eq:conformal_set}}
\Return $\{u_r^{(l)}\}_{l=1}^S$ and the ensemble statistics\;
\end{algorithm}

\subsection{Calibration of predictive intervals}
\label{Sec:calibration}

Finally, the spread of the $S$ solutions of Eq.~\eqref{eq:ensemble} describes the uncertainty left by the observations, but only as far as the learned conditional law is correct, so that the spread need not attain a prescribed coverage. We therefore construct predictive intervals in two steps: we first form a band from the ensemble alone and then calibrate the band on held-out instances by split conformal prediction~\cite{vovk2005algorithmic,lei2018distribution,angelopoulos2023conformal}, which has also been applied to neural operators~\cite{moya2025conformalized,mollaali2024conformalized}. For both steps, let $X$ denote the data of one problem instance, that is, the observations, the initial state, and the loads, and let $Y$ be the true solution at a fixed time on the grid $\{\mathbf x_q\}_{q=1}^Q$.

In the first step, let $m_X$ and $\varsigma_X$ be the pointwise mean and standard deviation of the solutions of the $S$ samples for $X$, and let $m_X^{(-l)}$ and $\varsigma_X^{(-l)}$ be the same quantities without the $l$th sample. The leave-one-out deviations
\begin{equation}
 \kappa_l:=\max_{1\le q\le Q}\frac{|u_r^{(l)}(\mathbf x_q)-m_X^{(-l)}(\mathbf x_q)|}{\varsigma_X^{(-l)}(\mathbf x_q)},\qquad l=1,\ldots,S,
 \label{eq:loo}
\end{equation}
measure how far each sample lies from the remaining samples over the whole grid at once. With $c_X$ the empirical $(1-\alpha_0)$ quantile of $\kappa_1,\ldots,\kappa_S$, the half width $w_X:=\max\{c_X\varsigma_X,w_{\min}\}$ with a small $w_{\min}>0$ defines the raw interval $m_X\pm w_X$.

In the second step, we correct the raw interval with true solutions of held-out instances. The nonconformity score
\begin{equation}
 s(X,Y):=\max_{1\le q\le Q}\frac{|Y(\mathbf x_q)-m_X(\mathbf x_q)|}{w_X(\mathbf x_q)}
 \label{eq:conformal_score}
\end{equation}
satisfies $s(X,Y)\le\tau$ if and only if $|Y-m_X|\le\tau w_X$ at every grid point. Given calibration pairs $(X_i,Y_i)$, $i=1,\ldots,n_c$, not used in training, let $\widehat\tau$ be the $\lceil(n_c+1)(1-\alpha)\rceil$-th smallest of the scores $s_i:=s(X_i,Y_i)$. For a new instance $X_{n_c+1}$, the calibrated prediction set is
\begin{equation}
 \mathcal C(X_{n_c+1}):=\Bigl\{Y:\ |Y(\mathbf x_q)-m_{X_{n_c+1}}(\mathbf x_q)|\le\widehat\tau\,w_{X_{n_c+1}}(\mathbf x_q),\ q=1,\ldots,Q\Bigr\},
 \label{eq:conformal_set}
\end{equation}

\begin{proposition}[Simultaneous coverage]
\label{prop:conformal}
If $(X_1,Y_1),\ldots,(X_{n_c+1},Y_{n_c+1})$ are exchangeable and the generator is fixed, then $\Prob\bigl(Y_{n_c+1}\in\mathcal C(X_{n_c+1})\bigr)\ge1-\alpha$, jointly over all grid points and independently of the accuracy of the generator.
\end{proposition}
\begin{proof}
By Eq.~\eqref{eq:conformal_score}, $Y_{n_c+1}\in\mathcal C(X_{n_c+1})$ if and only if $s_{n_c+1}\le\widehat\tau$, and the scores are exchangeable because the generator does not depend on the calibration and test pairs. The standard rank argument of split conformal prediction~\cite{vovk2005algorithmic,lei2018distribution} completes the proof.
\end{proof}

\subsection{Offline and online procedures}
\label{Sec:procedures}

To summarize, Lego-Diffusion consists of three stages, which Algorithms~\ref{alg:offline} and~\ref{alg:online} list step by step.
\begin{enumerate}
\item \textbf{Offline training.} For each mechanism, coefficient fields are drawn from the prior, the blocks are computed by Eq.~\eqref{eq:blockdef}, and observations of the same fields are simulated by Eq.~\eqref{eq:condition}. The conditional \ac{EDM} of Sec.~\ref{Sec:coordinates} is trained on the resulting pairs of block coordinates and observations, without solution trajectories. A new mechanism is added by training one additional generator.
\item \textbf{Online prediction.} For a new problem instance, $S$ samples of every unknown block are generated from the observations. The $l$th samples are assembled with the exact blocks by Eq.~\eqref{eq:assembly}, and each assembly is integrated by Eq.~\eqref{eq:timestep}, with one matrix factorization for a linear system. The $S$ solutions give the ensemble mean and variance of Eq.~\eqref{eq:ensemble}.
\item \textbf{Calibration of the intervals.} Optionally, the raw interval is formed from the ensemble of each instance by Eq.~\eqref{eq:loo}, the factor $\widehat\tau$ is computed once from held-out instances with known solutions, and the calibrated interval of Eq.~\eqref{eq:conformal_set} is reported for every new instance.
\end{enumerate}

\section{Numerical experiments}
\label{Sec:numerical_experiments}\label{Sec:settings}

In this section, we test Lego-Diffusion on three groups of instances of Eq.~\eqref{eq:pde}: linear problems with generated diffusion, advection, and reaction blocks in two and three dimensions (Sec.~\ref{Sec:2d}), the porous medium equation with an unstructured drift block and a nonlinear term (Sec.~\ref{Sec:ex6}), and the Navier--Stokes equations with a generated load (Sec.~\ref{Sec:ex7}). The settings shared by all problems are summarized below, and \ref{app:details} gives the details.

Regarding the setup, all problems are periodic, with random coefficient and forcing fields on $64^2$ grid points in two and $32^3$ in three dimensions. Each unknown field is observed at 5\% of the grid points, that is, at 205 and 1,638 points, with Gaussian noise of 5\% of the spatial standard deviation of the field (Table~\ref{tab:data_settings}). All generators use the same matrix U-Net denoiser with about $4.3\times10^6$ parameters and 24 Heun steps, and the prediction is the mean of eight solutions, $\bar u_r$ in Eq.~\eqref{eq:ensemble} with $S=8$. We report relative $L^2(\Omega)$ errors with respect to the reference solution computed with the exact coefficients in the same trial space and with the same integrator, averaged over 200 test instances, so that the errors reflect only the generated blocks. Unless stated otherwise, the initial states are random with unit $L^2(\Omega)$ norm.

As a baseline, DiffusionPDE~\cite{huang2024diffusionpde} generates the coefficient and the solution jointly from the same observations, guided by the observations and the initial state (\ref{app:dpde}). Since each DiffusionPDE model learns the solution at one output time, one model is trained for each output time on 20,000 solutions of the reference solver, and the prediction is again the mean of eight samples. Times are wall clock times on one NVIDIA RTX 4090 GPU shared by several runs and indicate the order of magnitude only.

\subsection{Linear problems with dissipative and conservative blocks}
\label{Sec:2d}

We first consider the linear problems with $\mathcal K\subset\{D,A,R\}$, $\mathcal P=0$, and $f=0$ in Eq.~\eqref{eq:pde}, which include the exemplary system of Sec.~\ref{Sec:method}. The problems are ordered so that each step adds one ingredient. The diffusion and advection generators are first tested separately on equations with a single block, which are reported in \ref{app:figures} and in the first rows of Table~\ref{tab:example1}. Next, the two generated blocks are assembled into the advection--diffusion equation (Sec.~\ref{Sec:ex4}), on which the calibrated intervals are then evaluated (Sec.~\ref{Sec:uq2d}). Then, the reaction generator is added, which gives the \ac{ADR} equation (Sec.~\ref{Sec:ex5}). Finally, the same steps are repeated in three dimensions (Sec.~\ref{Sec:3d}). In two dimensions, the trial space consists of the real Fourier modes $\cos(\mathbf p\cdot\mathbf x)$ and $\sin(\mathbf p\cdot\mathbf x)$ with integer wavevectors $1\le\|\mathbf p\|_\infty\le4$, one of each pair $\pm\mathbf p$, which gives $r=80$, and all equations are integrated with $\Delta t=0.05$, by implicit midpoint for pure advection and by backward Euler otherwise. Table~\ref{tab:example1} lists the errors in two dimensions at the output times $t=0.05$, $0.1$, $0.2$, and $0.5$.

\begin{table}[!htbp]
\footnotesize
\renewcommand{\arraystretch}{1.15}
\setlength{\tabcolsep}{3pt}
\centering
\caption{\textbf{Linear problems in two dimensions.} Relative $L^2$ errors [\%] at $t_1,\ldots,t_4=0.05,0.1,0.2,0.5$, training time [h], and inference time per instance [s], summed over the models of all output times for DiffusionPDE. Best errors are in bold, and a dash marks reused generators.}
\label{tab:example1}
\begin{tabular}{llcccccc}
\toprule
Problem & Method & $t_1$ & $t_2$ & $t_3$ & $t_4$ & Training [h] & \makecell{Inference, all\\outputs [s/instance]} \\
\midrule
\multirow{2}{*}{Diffusion} & Lego-Diffusion & \textbf{0.71} & \textbf{1.20} & \textbf{1.67} & \textbf{1.88} & 1.90 & 0.29 \\
 & DiffusionPDE & 1.46 & 2.14 & 3.21 & 14.71 & 5.17 & 7.26 \\
\midrule
\multirow{2}{*}{Advection} & Lego-Diffusion & \textbf{0.80} & \textbf{1.59} & \textbf{3.15} & \textbf{7.38} & 4.19 & 0.29 \\
 & DiffusionPDE & 2.79 & 6.41 & 8.01 & 10.07 & 5.17 & 7.30 \\
\midrule
\multirow{2}{*}{Advection--diffusion} & Lego-Diffusion & \textbf{0.87} & \textbf{1.51} & \textbf{2.18} & \textbf{2.71} & -- & 0.58 \\
 & DiffusionPDE & 3.98 & 6.38 & 9.83 & 13.46 & 5.17 & 7.30 \\
\midrule
\multirow{2}{*}{\makecell[l]{Advection--\\diffusion--reaction}} & Lego-Diffusion & \textbf{0.91} & \textbf{1.62} & \textbf{2.47} & \textbf{3.41} & 3.65 & 0.87 \\
 & DiffusionPDE & 5.09 & 8.31 & 10.93 & 18.58 & 5.28 & 7.30 \\
\bottomrule
\end{tabular}
\end{table}

\subsubsection{Advection--diffusion equation}
\label{Sec:ex4}

Next, the advection--diffusion equation $\partial_t u+\mathbf b\cdot\nabla u=\nabla\cdot(k\nabla u)$ is assembled from the generated diffusion and advection blocks without retraining (Sec.~\ref{Sec:assembly}). No generator is trained for the advection--diffusion problem, whereas DiffusionPDE is trained on trajectories of the advection--diffusion problem. At $t=0.5$, the Lego-Diffusion error is 2.71\%, against 13.46\% for DiffusionPDE (Table~\ref{tab:example1}, Fig.~\ref{fig:ex4}). The advection--diffusion error is also below the pure advection error of \ref{app:figures}, since diffusion damps the error inherited from earlier steps, in line with the contraction factor of Theorem~\ref{thm:error}.

\begin{figure}[!htbp]
\centering
\includegraphics[width=\linewidth]{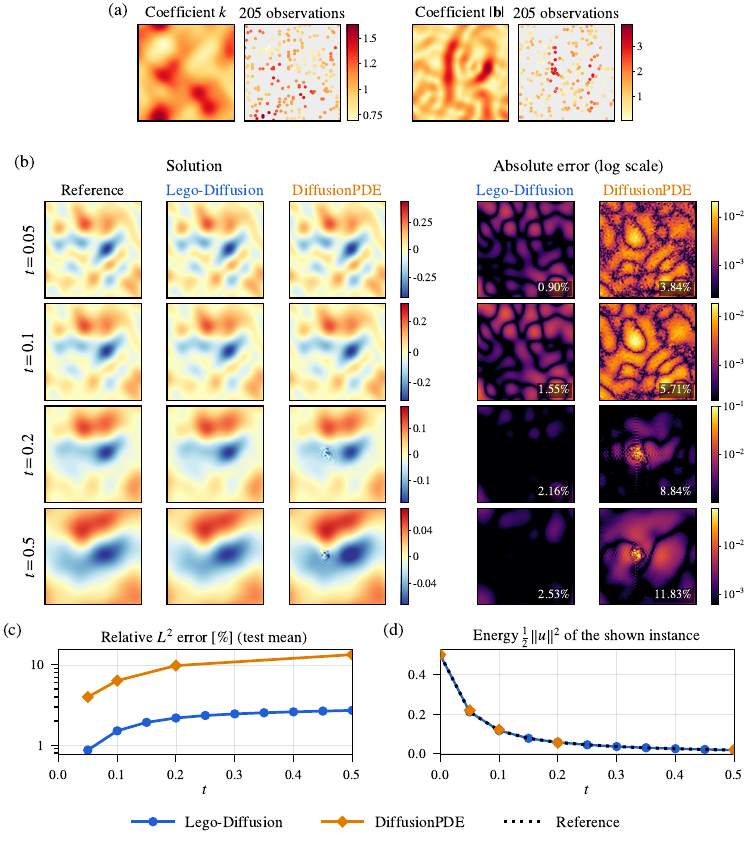}
\caption{\textbf{Advection--diffusion equation} on $[0,2\pi)^2$, assembled from the generated diffusion and advection blocks without retraining. Shown is the test instance with the median Lego-Diffusion error at the final time: (a) coefficients and sensor observations; (b) reference, predictions of both methods, and absolute errors at the output times; (c) error averaged over the test instances; (d) energy of the solutions.}
\label{fig:ex4}
\end{figure}

\subsubsection{Uncertainty quantification}
\label{Sec:uq2d}

With the advection--diffusion equation as the test problem, we next evaluate the calibrated intervals of Sec.~\ref{Sec:calibration} at $t=0.5$. For both methods, $S=64$ samples are generated per instance, and the error of the 64-sample ensemble mean of Lego-Diffusion is 2.50\%. The raw interval uses $\alpha_0=0.05$ and the lower bound $w_{\min}$ of the half width equal to $10^{-3}$ times the root mean square of the ensemble mean. For the calibration, we use $n_c=200$ and $\alpha=1/(n_c+1)$, so that $\widehat\tau$ is the largest calibration score and the nominal level is $99.5\%$. To average out the choice of the calibration set, the 200 validation and 200 test instances are pooled and split at random into calibration and evaluation sets of 200 instances each, 1,000 times, and the results are averaged over the splits.

Two remarks concern the interpretation of the coverage. First, since 64 of the validation instances were used to select the stored generator weights, the instances are not exactly exchangeable. Second, with the random splitting of the pooled instances, an evaluation score falls below the largest of 200 calibration scores with probability $200/201$ for any method, so that the calibrated coverage of 99.5\% is expected by construction. The methods are therefore compared by the raw coverage and by the calibrated width.

Regarding the results, the raw interval of Lego-Diffusion, computed from the samples alone, already contains 97.5\% of the test fields at all grid points, and the calibration widens the raw interval moderately, with $\widehat\tau=1.36$ (Table~\ref{tab:uq}). In contrast, the raw interval of DiffusionPDE contains 77.0\% of the test fields and is widened by $\widehat\tau=4.76$. At the same coverage, the calibrated width is 0.317 for Lego-Diffusion and 5.865 for DiffusionPDE, about 18.5 times larger, and the calibrated Lego-Diffusion intervals keep the spatial shape of the raw intervals (Fig.~\ref{fig:uq}). The accuracy and the width also depend on the observations. With fewer sensors, the error and the width increase: with 1\% of the grid points observed, the error at $t=0.5$ is 16.04\%, compared with 2.71\% for 5\%, whereas the noise level has a smaller effect in the tested range (Fig.~\ref{fig:uq_ablation}).

\begin{table}[!htbp]
\footnotesize
\setlength{\tabcolsep}{3.5pt}
\renewcommand{\arraystretch}{1.2}
\centering
\caption{\textbf{Advection--diffusion equation: uncertainty quantification} at $t=0.5$. The error is that of the 64-sample mean, coverage is the fraction of evaluation fields inside the interval at every grid point, the width is relative to the root mean square of the reference, and all quantities are averaged over 1,000 random calibration/evaluation splits, with the standard deviation of the calibrated coverage.}
\label{tab:uq}
\begin{tabular}{lcccccc}
\toprule
Method & Error [\%] & $\widehat\tau$ & \multicolumn{2}{c}{Coverage [\%]} & \multicolumn{2}{c}{Width} \\
\cmidrule(lr){4-5}\cmidrule(lr){6-7}
 & & & Raw & Calibrated & Raw & Calibrated \\
\midrule
Lego-Diffusion & 2.50 & 1.36 & 97.5 & $99.5\pm0.7$ & 0.233 & 0.317 \\
DiffusionPDE & 13.08 & 4.76 & 77.0 & $99.5\pm0.7$ & 1.232 & 5.865 \\
\bottomrule
\end{tabular}
\end{table}

\begin{figure}[!htbp]
\centering
\includegraphics[width=\linewidth]{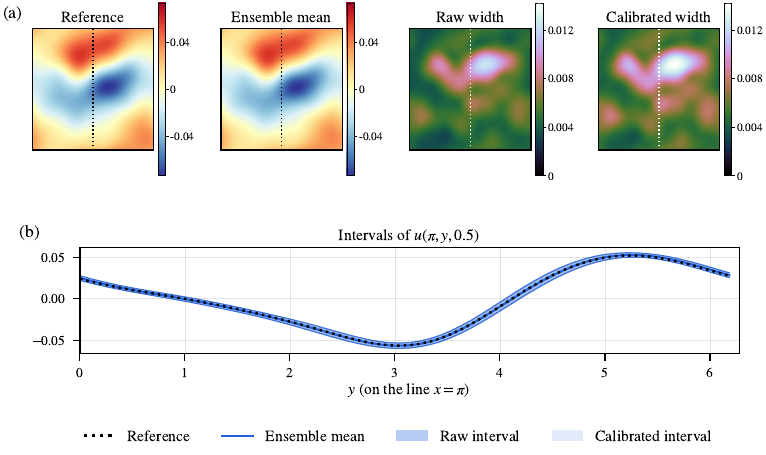}
\caption{\textbf{Advection--diffusion equation: uncertainty quantification} at $t=0.5$ for the instance of Fig.~\ref{fig:ex4}, calibrated on the validation instances ($\widehat\tau=1.15$). (a) Reference, ensemble mean, and interval widths; (b) intervals along the dotted line $x=\pi$.}
\label{fig:uq}
\end{figure}

\FloatBarrier
\subsubsection{Advection--diffusion--reaction equation}
\label{Sec:ex5}

As the last problem in two dimensions, the reaction generator is added, and the three generated blocks are assembled into the \ac{ADR} equation~\eqref{eq:exp_adr} without retraining. For a spatially varying \(\mu\), the mean of the exact solution changes as \(\frac{d}{dt}\int_\Omega u\,d\mathbf x=-\int_\Omega\mu u\,d\mathbf x\) even for an initial condition with zero mean, whereas the trial space without the constant mode keeps the mean at zero. The reference solution is computed in the same trial space, so that the reported errors measure the generated blocks within this space and exclude the change of the mean. All 1,600 generated reaction samples are symmetric positive definite, with smallest eigenvalue 2.33. At $t=0.5$, the error is 3.41\%, against 18.58\% for DiffusionPDE, which was trained on trajectories of the \ac{ADR} problem (Table~\ref{tab:example1}, Fig.~\ref{fig:ex5}). The reaction block increases the damping but also adds the reaction block error, 5.36\%, to the sum in Eq.~\eqref{eq:rollout_summary}, so that the error rises slightly above the advection--diffusion error. In addition, all 1,600 rollouts of the \ac{ADR} problem satisfy the error bounds of Sec.~\ref{Sec:assembly} at every time step, as verified in \ref{app:theory}.

\begin{figure}[!htbp]
\centering
\includegraphics[width=\linewidth]{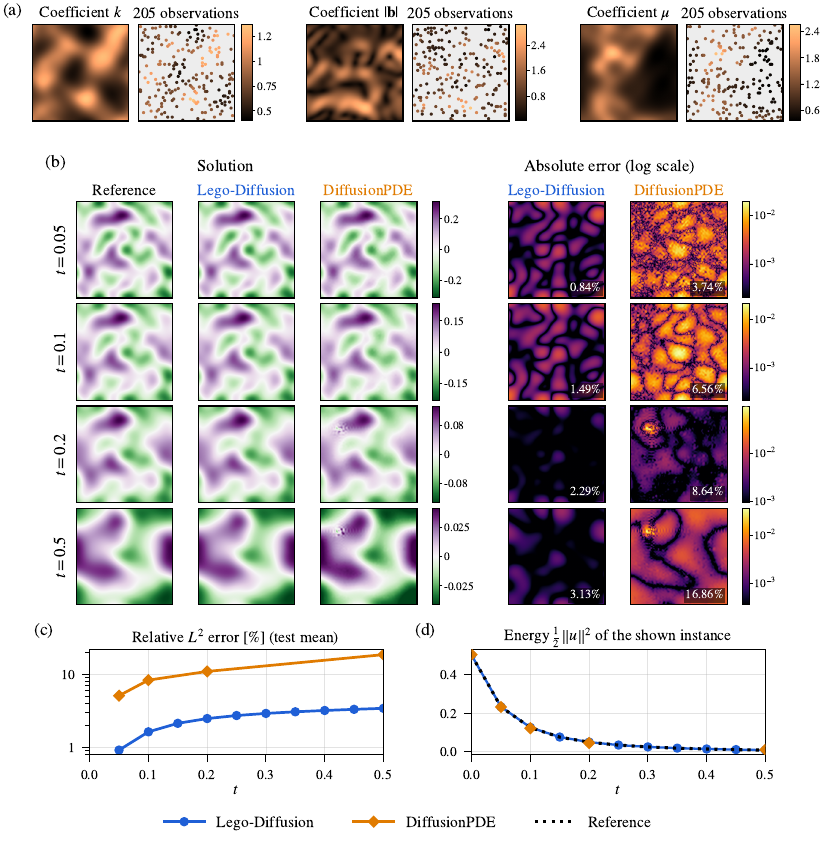}
\caption{\textbf{Advection--diffusion--reaction equation} on $[0,2\pi)^2$, assembled from the generated diffusion, advection, and reaction blocks without retraining. Shown is the test instance with the median Lego-Diffusion error at the final time: (a) coefficients and sensor observations; (b) reference, predictions of both methods, and absolute errors at the output times; (c) error averaged over the test instances; (d) energy of the solutions.}
\label{fig:ex5}
\end{figure}

\subsubsection{Three dimensions}
\label{Sec:3d}\label{Sec:ex8}\label{Sec:ex9}\label{Sec:ex10}

In three dimensions, the sequence of the diffusion, advection--diffusion, and \ac{ADR} equations is repeated. The trial space consists of the Fourier modes with $1\le\|\mathbf p\|_\infty\le2$, which gives $r=124$. Each coefficient is observed at 1,638 points, and all equations are integrated by backward Euler with $\Delta t=0.05$. A diffusion and a reaction generator are trained as in two dimensions, whereas the advection block is assembled exactly from a known velocity, the curl of a random vector potential. DiffusionPDE is trained and evaluated at the final time only, since a training step on the $32^3$ volumes costs about eight times more than in two dimensions.

For the diffusion equation, the error reaches 3.49\% at $t=0.5$, against 9.47\% for DiffusionPDE (Table~\ref{tab:example3}). The advection--diffusion equation reuses the diffusion generator without retraining, and since the advection block is exact, the error of 3.48\% nearly equals the diffusion error, against 22.82\% for DiffusionPDE, which was trained on trajectories of the three-dimensional advection--diffusion problem. The \ac{ADR} equation adds the generated reaction block, the least accurate block with an error of 13.90\% (Table~\ref{tab:data_settings}), and the error at $t=0.5$ rises to 7.24\%, against 32.97\% for DiffusionPDE (Fig.~\ref{fig:ex10}).

\begin{table}[!htbp]
\footnotesize
\renewcommand{\arraystretch}{1.15}
\setlength{\tabcolsep}{3.5pt}
\centering
\caption{\textbf{Three-dimensional problems.} Relative $L^2$ errors [\%] at $t_1,\ldots,t_4=0.05,0.1,0.2,0.5$, training time [h], and inference time per instance [s]. DiffusionPDE is trained for the final time only, and the advection block is exact. Best errors are in bold, and a dash marks reused generators.}
\label{tab:example3}
\begin{tabular}{llcccccc}
\toprule
Problem & Method & $t_1$ & $t_2$ & $t_3$ & $t_4$ & Training [h] & \makecell{Inference\\{[s/instance]}} \\
\midrule
\multirow{2}{*}{Diffusion} & Lego-Diffusion & 0.66 & 1.25 & 2.21 & \textbf{3.49} & 3.60 & 0.27 \\
 & DiffusionPDE & -- & -- & -- & 9.47 & 1.92 & 7.43 \\
\midrule
\multirow{2}{*}{Advection--diffusion} & Lego-Diffusion & 0.66 & 1.25 & 2.20 & \textbf{3.48} & -- & 0.27 \\
 & DiffusionPDE & -- & -- & -- & 22.82 & 1.93 & 7.59 \\
\midrule
\multirow{2}{*}{\makecell[l]{Advection--\\diffusion--reaction}} & Lego-Diffusion & 1.05 & 2.06 & 3.85 & \textbf{7.24} & 3.57 & 0.54 \\
 & DiffusionPDE & -- & -- & -- & 32.97 & 2.00 & 7.47 \\
\bottomrule
\end{tabular}
\end{table}

\begin{figure}[!htbp]
\centering
\includegraphics[width=\linewidth]{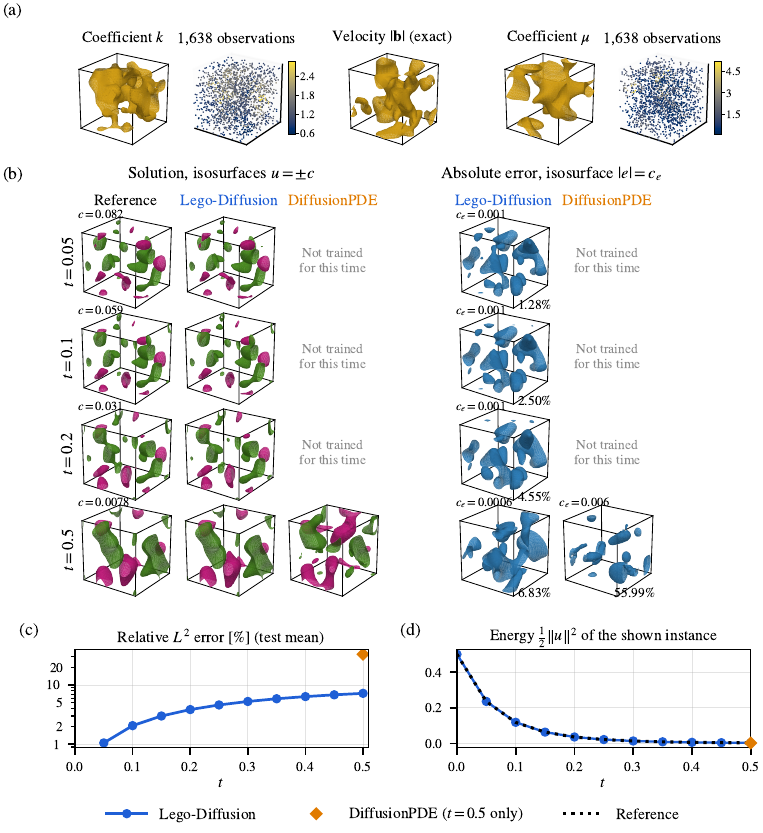}
\caption{\textbf{Three-dimensional advection--diffusion--reaction equation} on $[0,2\pi)^3$, with generated diffusion and reaction blocks and the exact advection block. Shown is the test instance with the median Lego-Diffusion error at the final time: (a) isosurfaces of the coefficients and sensor observations; (b) isosurfaces of the solutions and absolute errors, where DiffusionPDE is trained for $t=0.5$ only; (c) error averaged over the test instances; (d) energy of the solutions.}
\label{fig:ex10}
\end{figure}

For the three-dimensional \ac{ADR} equation, the calibration of Sec.~\ref{Sec:uq2d} is applied with the same settings, and the intervals are now simultaneous over all $32^3$ grid points (Table~\ref{tab:uq3d}). The errors of the 64-sample ensemble means are 6.72\% for Lego-Diffusion and 31.66\% for DiffusionPDE. The raw interval of Lego-Diffusion contains 98.7\% of the test fields and is changed little by the calibration, with $\widehat\tau=1.20$, whereas the raw interval of DiffusionPDE contains 88.7\% and requires $\widehat\tau=1.63$. The calibrated widths are 0.837 and 6.741, about eight times apart. In Fig.~\ref{fig:uq3d}, the Lego-Diffusion interval follows the reference, whereas the DiffusionPDE interval exceeds the amplitude of the solution.

\begin{table}[!htbp]
\footnotesize
\renewcommand{\arraystretch}{1.2}
\centering
\caption{\textbf{Three-dimensional advection--diffusion--reaction equation: uncertainty quantification} at $t=0.5$, with the quantities of Table~\ref{tab:uq}.}
\label{tab:uq3d}
\begin{tabular}{lcccccc}
\toprule
Method & Error [\%] & $\widehat\tau$ & \multicolumn{2}{c}{Coverage [\%]} & \multicolumn{2}{c}{Width} \\
\cmidrule(lr){4-5}\cmidrule(lr){6-7}
 & & & Raw & Calibrated & Raw & Calibrated \\
\midrule
Lego-Diffusion & 6.72 & 1.20 & 98.7 & $99.5\pm0.8$ & 0.701 & 0.837 \\
DiffusionPDE & 31.66 & 1.63 & 88.7 & $99.5\pm0.7$ & 4.146 & 6.741 \\
\bottomrule
\end{tabular}
\end{table}

\begin{figure}[!htbp]
\centering
\includegraphics[width=\linewidth]{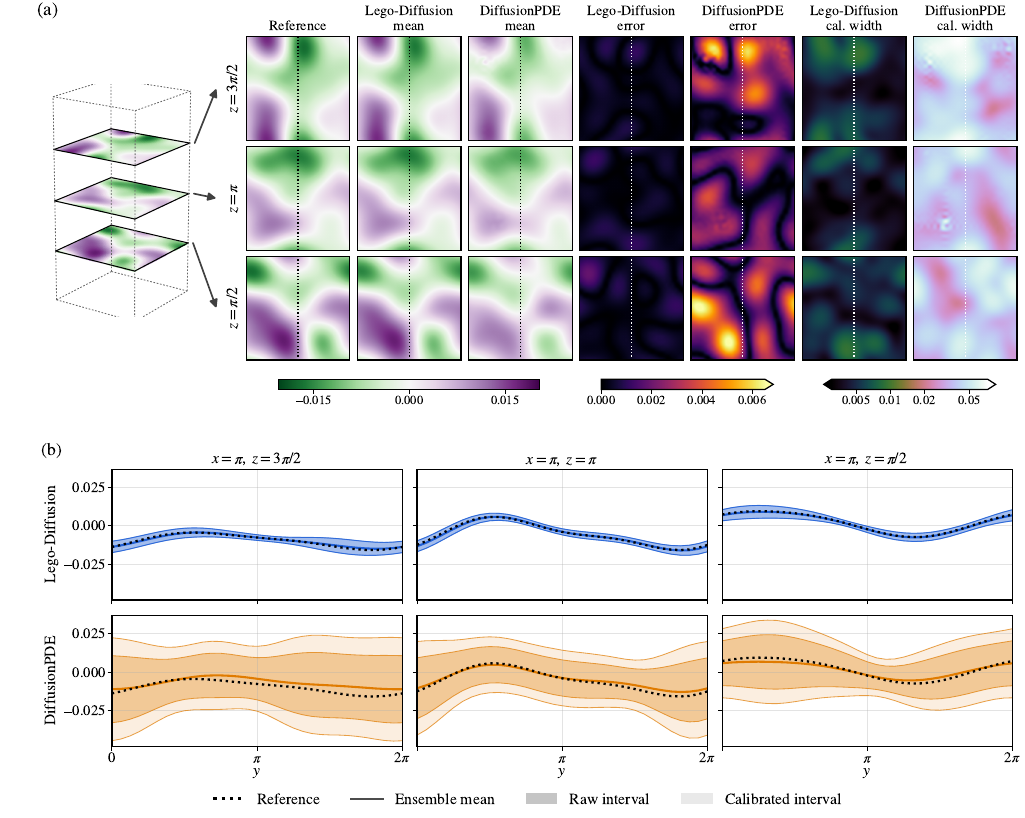}
\caption{\textbf{Three-dimensional advection--diffusion--reaction equation: uncertainty quantification} at $t=0.5$ for the median instance ($\widehat\tau=0.98$ for Lego-Diffusion and $1.54$ for DiffusionPDE). (a) Reference, ensemble means, absolute errors, and calibrated widths on the cuts $z=\pi/2,\pi,3\pi/2$; (b) raw and calibrated intervals along the dotted line $x=\pi$ of each cut.}
\label{fig:uq3d}
\end{figure}

\FloatBarrier
\subsection{Porous medium equation with drift and reaction}
\label{Sec:2d_nonlinear}\label{Sec:ex6}

In contrast to the linear problems of Sec.~\ref{Sec:2d}, the porous medium problem contains a nonlinear term and a block without sign structure. We consider the \ac{PME} with drift and reaction,
\begin{equation}
 \partial_t u=\Delta(u^2)-\nabla\cdot(\mathbf V u)-10\,\mu u,\qquad \mathbf x\in[0,2)^2,\qquad t\in(0,0.02],
 \label{eq:exp_pme_reaction}
\end{equation}
which combines degenerate nonlinear diffusion, transport by a compressible drift, and a spatially varying reaction. In the notation of Eq.~\eqref{eq:pde}, $\mathcal K=\{V,R\}$ with $V\in\mathcal K_{\rm u}$ and $R\in\mathcal K_{\rm d}$, the weight $\gamma_R=10$, and $\mathcal P(u)=-\Delta(u^2)$. Both the drift $\mathbf V$, the gradient of a random potential, and the reaction coefficient $\mu$ are unknown, and each field is observed at 205 noisy points.

\begin{figure}[!htbp]
\centering
\includegraphics[width=\linewidth]{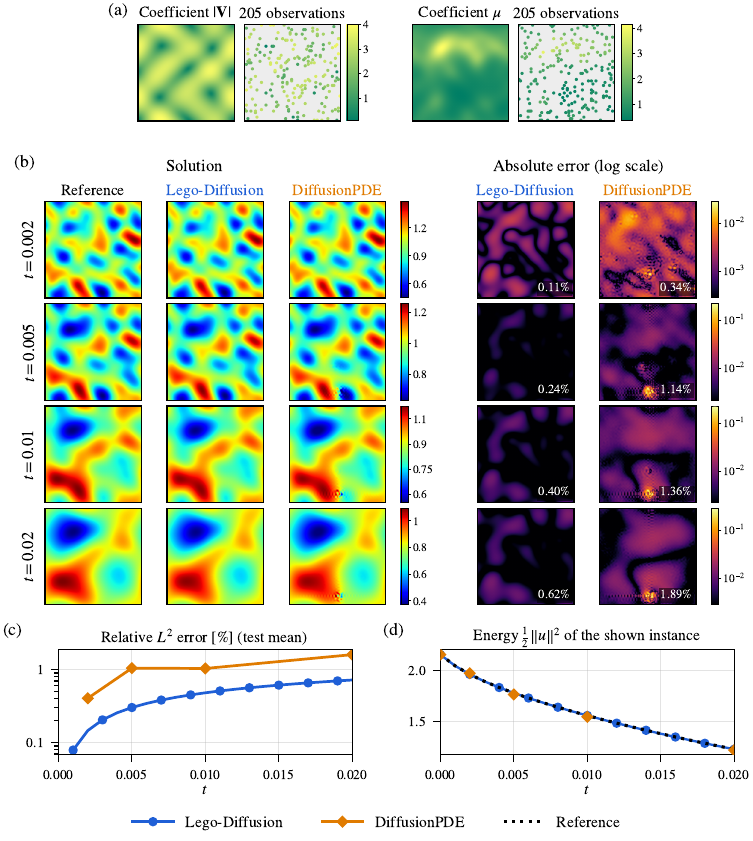}
\caption{\textbf{Porous medium equation with drift and reaction} on $[0,2)^2$, with a generated drift block and the reused reaction generator. Shown is the test instance with the median Lego-Diffusion error at the final time: (a) coefficients and sensor observations; (b) reference, predictions of both methods, and absolute errors at the output times; (c) error averaged over the test instances; (d) energy of the solutions.}
\label{fig:ex6}
\end{figure}

For the discretization, the trial space consists of the 80 real Fourier modes of Sec.~\ref{Sec:2d}, rescaled to period two, together with the constant mode. The initial state $u_0=1+0.8\,w/\max|w|$ differs for every instance, where $w$ is a combination of the trial modes with $\|\mathbf p\|_\infty\ge2$ and independent standard Gaussian coefficients, so that $u_0$ is positive and bounded below by $0.2$ and oscillates on the finest scales of the trial space. The nonlinear term is evaluated directly from the state, and the backward Euler steps with $\Delta t=0.001$ are solved by Newton's method.

Regarding the generators, the drift block has no symmetry or sign structure, since the drift is compressible. A drift generator is therefore trained for the porous medium problem with the unstructured coordinates of Definition~\ref{def:coordinates}. The reaction generator of Sec.~\ref{Sec:2d}, in contrast, is reused without retraining, although the reaction generator was trained in a trial space without the constant mode. The generated reaction blocks enter through an explicit linear transfer between the two trial spaces, which is described in \ref{app:transfer}.

Although the drift block has no sign structure, the generated dynamics keeps one structural property, the conservation of mass in the absence of reaction. Since $\nabla\phi_1=\mathbf 0$ for the constant mode $\phi_1$, the first row of the drift block vanishes, $(\mathbf A_V)_{1m}=-\int_\Omega\nabla\phi_1\cdot\mathbf V\phi_m\,d\mathbf x=0$. The first row is excluded from the coordinates, so that $(\widehat{\mathbf A}_V)_{1m}\equiv0$ for every sample. The first entry of the porous medium term vanishes for the same reason, and since the Fourier basis is orthogonal, the first equation of the Galerkin system without reaction reads $|\Omega|\,\dot a_1=0$. Without reaction, the generated dynamics therefore conserves the total mass exactly,
\begin{equation}
 \frac{d}{dt}\int_\Omega u_r\,d\mathbf x=|\Omega|\,\dot a_1=0 .
 \label{eq:struct_mass}
\end{equation}
With the reaction, mass is removed nonuniformly, $\frac{d}{dt}\int_\Omega u_r\,d\mathbf x=-10\int_\Omega\mu u_r\,d\mathbf x$ for the exact reaction block, and the predicted mass depends on the accuracy of the reaction block. The largest relative deviation of the predicted mass from the reference mass is 1.7\%.

Regarding accuracy, Lego-Diffusion is more accurate at every output time, with errors between two and three and a half times smaller than the DiffusionPDE errors and 0.72\% against 1.60\% at $t=0.02$ (Table~\ref{tab:example2}, Fig.~\ref{fig:ex6}). For the porous medium problem, only the drift generator was trained, whereas DiffusionPDE required four new models, one for each output time.

\begin{table}[!htbp]
\footnotesize
\renewcommand{\arraystretch}{1.15}
\setlength{\tabcolsep}{3.5pt}
\centering
\caption{\textbf{Nonlinear problems in two dimensions.} Quantities as in Table~\ref{tab:example1}, with $t_1,\ldots,t_4=0.002,0.005,0.01,0.02$ for the porous medium equation and $0.5,1,2,4$ for the Navier--Stokes equations.}
\label{tab:example2}
\begin{tabular}{llcccccc}
\toprule
Problem & Method & $t_1$ & $t_2$ & $t_3$ & $t_4$ & Training [h] & \makecell{Inference, all\\outputs [s/instance]} \\
\midrule
\multirow{2}{*}{\makecell[l]{Porous medium,\\drift and reaction}} & Lego-Diffusion & \textbf{0.15} & \textbf{0.30} & \textbf{0.48} & \textbf{0.72} & 2.27 & 0.42 \\
 & DiffusionPDE & 0.41 & 1.05 & 1.03 & 1.60 & 5.17 & 7.31 \\
\midrule
\multirow{2}{*}{Navier--Stokes} & Lego-Diffusion & \textbf{0.87} & \textbf{1.69} & \textbf{3.21} & \textbf{6.96} & 0.59 & 0.13 \\
 & DiffusionPDE & 1.93 & 4.61 & 22.25 & 75.90 & 5.17 & 7.26 \\
\bottomrule
\end{tabular}
\end{table}

\FloatBarrier
\subsection{Forced Navier--Stokes equations}
\label{Sec:ex7}

Finally, we consider forced incompressible flow at low viscosity with a forcing known only at a few sensors. In vorticity form, the equations read
\begin{equation}
 \partial_t\omega+\mathbf u\cdot\nabla\omega=\nu\Delta\omega+f,\qquad \nu=10^{-4},\qquad \mathbf x\in[0,2\pi)^2,\qquad t\in(0,4],
 \label{eq:exp_ns}
\end{equation}
where $\mathbf u$ is the velocity recovered from the vorticity $\omega$ and the forcing $f$ is unknown. In the notation of Eq.~\eqref{eq:pde}, $\mathcal K=\{D\}$ with the known coefficient $k=\nu$, $\mathcal P(\omega)=\mathbf u\cdot\nabla\omega$, and $f$ is the unknown field.

\begin{figure}[!htbp]
\centering
\includegraphics[width=\linewidth]{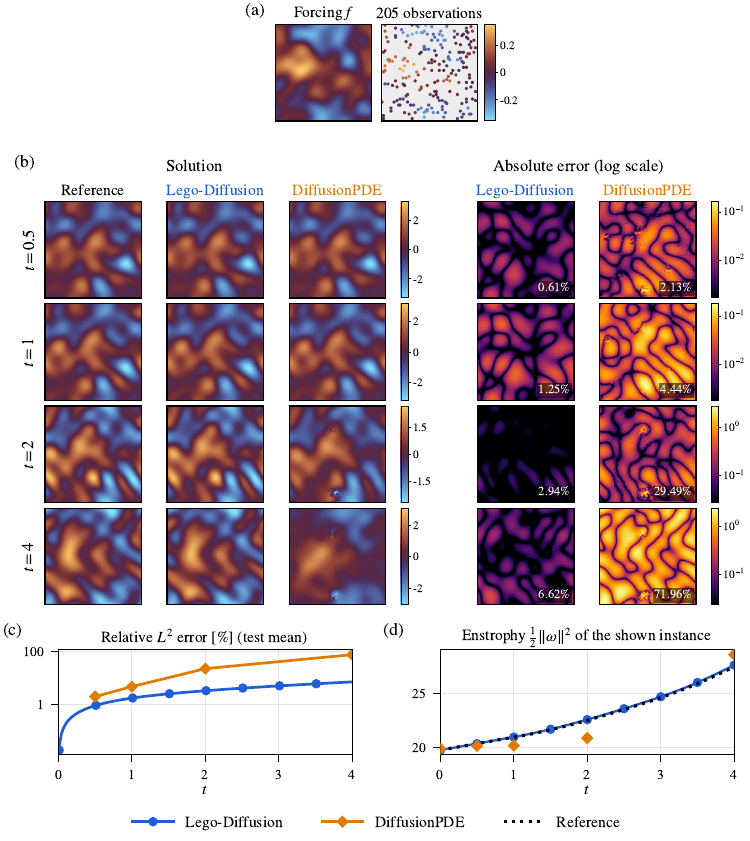}
\caption{\textbf{Forced Navier--Stokes equations} with $\nu=10^{-4}$ on $[0,2\pi)^2$ and a generated forcing load. Shown is the test instance with the median Lego-Diffusion error at the final time: (a) coefficients and sensor observations; (b) reference, predictions of both methods, and absolute errors at the output times; (c) error averaged over the test instances; (d) enstrophy of the solutions.}
\label{fig:ex7}
\end{figure}

In contrast to the previous problems, the generated object is not a block but the load $\mathbf F$ of Eq.~\eqref{eq:galerkin}, encoded by the 80 coordinates $\mathbf z_F=\mathbf M^{-1}\mathbf F$ (Definition~\ref{def:coordinates}). The generated load is combined with the exact viscous block and with the convective term. The convective term is evaluated from the state exactly on the grid, so that the convective term conserves the energy and the enstrophy of the semi-discrete truncated system. The system is integrated by the classical fourth order Runge--Kutta method with $\Delta t=0.01$ from random initial vorticities with unit root mean square. The forcing generator is trained on 100,000 forcing fields (Table~\ref{tab:data_settings}).

Regarding accuracy, the error of the generated load acts as a persistent source in the vorticity equation, since the forcing does not depend on time. With the small viscosity, the load error is damped only weakly, and the Lego-Diffusion error grows from 0.87\% at $t=0.5$ to 6.96\% at $t=4$, whereas the DiffusionPDE error grows from 1.93\% to 75.90\% (Table~\ref{tab:example2}, Fig.~\ref{fig:ex7}). The two methods reach $t=4$ in different ways. Lego-Diffusion computes the 400 time steps of the nonlinear dynamics with the generated load, whereas DiffusionPDE infers the vorticity at the output time from the observations and the initial state through the learned joint distribution.

\FloatBarrier
\section{Conclusion}
\label{Sec:conclusion}

We introduced Lego-Diffusion as an efficient and reusable framework for predicting multiphysics dynamics from sparse and noisy coefficient observations. The framework learns individual Galerkin operator blocks and assembles the blocks into dynamical systems without retraining. Numerical experiments on six two-dimensional and three three-dimensional problems demonstrated the following properties.
\begin{enumerate}
\item[(i)] \textbf{Reusability and efficiency.} Each generator learns the mapping from sparse, noisy coefficient observations to an operator block and is trained on pairs of observations and exact blocks, without \ac{PDE} solves or solution trajectories. Once trained, the generated blocks can be combined with exact blocks and nonlinear terms and reused across initial conditions and forcing terms. The advection--diffusion problems in two and three dimensions required no new training, and the \ac{ADR} and porous medium problems reused previously trained generators. Under the reported protocol, Lego-Diffusion also required less inference time than DiffusionPDE.
\item[(ii)] \textbf{Structure preservation.} The generated diffusion and reaction blocks are dissipative, and the generated advection blocks are conservative. For the linear assemblies considered, the structure yields discrete energy estimates and a priori bounds of the solution errors by the block errors. All rollouts of the linear examples satisfied the bounds, and implicit midpoint preserved the energy of the advection rollouts to rounding error.
\item[(iii)] \textbf{Prediction accuracy and uncertainty.} Relative to the reference solutions, Lego-Diffusion attained final-time errors of 0.72--7.38\% in two dimensions and 3.48--7.24\% in three dimensions, compared with 1.60--75.90\% and 9.47--32.97\% for DiffusionPDE. In the uncertainty experiments, conformal calibration yielded intervals 8 to 18.5 times narrower than the DiffusionPDE intervals at the same empirical coverage of 99.5\%.
\end{enumerate}
In conclusion, properties (i)--(iii) support the use of Lego-Diffusion for efficient and reusable multiphysics prediction when physical coefficients are only partially observed. The theoretical guarantees apply within the chosen trial space to linear assemblies of dissipative and conservative blocks that do not depend on time. With weak dissipation, a persistent error can grow in time, as in the forced Navier--Stokes example, whose error grows from 0.87\% at $t=0.5$ to 6.96\% at $t=4$. Future work will consider time-dependent coefficients, nonlinear operator blocks, adaptive trial spaces, and larger three-dimensional problems.

\section*{Acknowledgments}
We gratefully acknowledge the support from DARPA MATHBAC program under grant number: HR0011-26-3-E152, the National Science Foundation (DMS-2533878, DMS-2053746, DMS-2134209, ECCS-2328241, CBET-2347401 and OAC-2311848), and U.S.~Department of Energy (DOE) Office of Science Advanced Scientific Computing Research program under the "Uncertainty Quantification for Multifidelity Operator Learning (MOLUcQ)" project (Project No. 81739), DE-SC0023161, the SciDAC LEADS Institute, and DOE--Fusion Energy Science, under grant number: DE-SC0024583.

\section*{Code availability}
The code and data generation scripts used in this study are available from the corresponding author upon request.

\appendix
\renewcommand{\thetheorem}{\Alph{section}.\arabic{theorem}}
\section{Energy stability and error analysis}
\label{app:theory}

This appendix proves the energy statements of Sec.~\ref{Sec:galerkin} and the rollout bound~\eqref{eq:rollout_summary} of Sec.~\ref{Sec:assembly}, and then verifies the bounds numerically. \ref{app:energy} states the energy laws of the semi-discrete system and of the two integrators of Eq.~\eqref{eq:timestep}, and \ref{app:perturbation} compares the rollouts of a generated and a reference operator. Throughout this appendix, we write $\mathbf A=\mathbf D+\mathbf C$, with $\mathbf D=\mathbf D^\top\succeq0$ and $\mathbf C^\top=-\mathbf C$, for a reference, a generated sample, or the mean of generated samples. All statements concern a fixed trial space and linear operators that do not depend on time, and $\|\boldsymbol\Phi\|_{\mathbf M\to\mathbf M}:=\|\mathbf M^{1/2}\boldsymbol\Phi\mathbf M^{-1/2}\|_2$ denotes the norm of a matrix $\boldsymbol\Phi$ induced by the mass norm of Sec.~\ref{Sec:galerkin}.

\subsection{Continuous and discrete energy laws}
\label{app:energy}

\begin{theorem}[Energy and contractivity]
\label{thm:energy}
Suppose $\widetilde{\mathbf D}\succeq\beta\mathbf I$ with $\beta\ge0$. The solution of $\mathbf M\dot{\mathbf a}+\mathbf A\mathbf a=\mathbf 0$ satisfies
\begin{equation}
 \frac{d}{dt}E(\mathbf a(t))=-\mathbf a(t)^\top\mathbf D\mathbf a(t),\qquad
 E(\mathbf a):=\frac12\normM{\mathbf a}^2,\qquad
 \normM{\mathbf a(t)}\le e^{-\beta t}\normM{\mathbf a_0}.
 \label{eq:continuousenergy}
\end{equation}
For $h>0$, backward Euler defines
\begin{equation}
 \mathbf a_{n+1}=\Phi_h(\mathbf A)\mathbf a_n,\qquad \Phi_h(\mathbf A):=(\mathbf M+h\mathbf A)^{-1}\mathbf M,
 \label{eq:BE}
\end{equation}
with the exact discrete energy identity and the norm bound
\begin{align}
 E(\mathbf a_{n+1})-E(\mathbf a_n)&=-h\,\mathbf a_{n+1}^\top\mathbf D\mathbf a_{n+1}
 -\tfrac12\normM{\mathbf a_{n+1}-\mathbf a_n}^2,\label{eq:BEenergy}\\
 \|\Phi_h(\mathbf A)\|_{\mathbf M\to\mathbf M}&\le q_{\mathbf A}:=(1+h\beta)^{-1}.\label{eq:contraction}
\end{align}
For $\mathbf D=\mathbf 0$, implicit midpoint has the map
\begin{equation}
 \mathbf Q_h(\mathbf C):=(\mathbf M+\tfrac h2\mathbf C)^{-1}(\mathbf M-\tfrac h2\mathbf C),\qquad
 \mathbf Q_h(\mathbf C)^\top\mathbf M\mathbf Q_h(\mathbf C)=\mathbf M,
 \label{eq:midpoint}
\end{equation}
so that implicit midpoint preserves $E(\mathbf a_n)$ exactly in exact arithmetic.
\end{theorem}
\begin{proof}
Multiplying the differential equation by $\mathbf a^\top$ gives the first identity, because $\mathbf a^\top\mathbf C\mathbf a=0$. Since $\mathbf a^\top\mathbf D\mathbf a\ge\beta\normM{\mathbf a}^2$, integration gives the exponential bound. Multiplying $\mathbf M(\mathbf a_{n+1}-\mathbf a_n)+h\mathbf A\mathbf a_{n+1}=\mathbf 0$ by $\mathbf a_{n+1}^\top$ and using
\[
 2\mathbf x^\top\mathbf M(\mathbf x-\mathbf y)=\normM{\mathbf x}^2-\normM{\mathbf y}^2+\normM{\mathbf x-\mathbf y}^2
\]
gives Eq.~\eqref{eq:BEenergy}. For any real $\mathbf v$,
\[
 (1+h\beta)\|\mathbf v\|_2^2\le\mathbf v^\top(\mathbf I+h\widetilde{\mathbf A})\mathbf v
 \le\|\mathbf v\|_2\,\|(\mathbf I+h\widetilde{\mathbf A})\mathbf v\|_2,
\]
so that $\mathbf I+h\widetilde{\mathbf A}$ is invertible and the inverse has norm at most $(1+h\beta)^{-1}$. The similarity relation
\begin{equation}
 \mathbf M^{1/2}\Phi_h(\mathbf A)\mathbf M^{-1/2}=(\mathbf I+h\widetilde{\mathbf A})^{-1}
 \label{eq:similarity}
\end{equation}
then proves Eq.~\eqref{eq:contraction}. Finally, multiplying the midpoint step by $(\mathbf a_{n+1}+\mathbf a_n)^\top/2$ removes the skew term, and the remaining term equals $E(\mathbf a_{n+1})-E(\mathbf a_n)$. Preservation for every initial vector gives Eq.~\eqref{eq:midpoint}.
\end{proof}

Regarding the interpretation, the backward Euler identity~\eqref{eq:BEenergy} separates the dissipation of the operator from the additional damping of the integrator, so that backward Euler cannot demonstrate energy conservation for $\mathbf D=\mathbf 0$. Implicit midpoint is therefore used in the experiments for an assembly of conservative blocks only.

\subsection{Operator perturbations and rollout error}
\label{app:perturbation}

With the energy laws at hand, we next compare the rollout of a generated operator with the rollout of the reference operator from the same initial state. Let $\mathbf A^\star=\mathbf D^\star+\mathbf C^\star$ denote the reference operator and $\widehat{\mathbf A}=\widehat{\mathbf D}+\widehat{\mathbf C}$ a generated operator, both satisfying the assumptions of Theorem~\ref{thm:energy} with coercivity constants $\beta_\star,\widehat\beta\ge0$. We define
\begin{equation}
 \delta:=\|\widetilde{\widehat{\mathbf A}}-\widetilde{\mathbf A}^\star\|_2,
 \qquad q_\star:=(1+h\beta_\star)^{-1},\qquad
 \widehat q:=(1+h\widehat\beta)^{-1}.
 \label{eq:perturbations}
\end{equation}
The following theorem bounds the difference of the backward Euler maps by $\delta$ and accumulates the one-step differences over $n$ steps.

\begin{theorem}[One-step and rollout bounds]
\label{thm:error}
The backward Euler maps satisfy
\begin{equation}
 \|\Phi_h(\widehat{\mathbf A})-\Phi_h(\mathbf A^\star)\|_{\mathbf M\to\mathbf M}
 \le h\delta\widehat q q_\star.
 \label{eq:stepbound}
\end{equation}
For the rollouts $\widehat{\mathbf a}_{n+1}=\Phi_h(\widehat{\mathbf A})\widehat{\mathbf a}_n$ and $\mathbf a_{n+1}^\star=\Phi_h(\mathbf A^\star)\mathbf a_n^\star$ with identical initial conditions $\mathbf a_0\ne\mathbf 0$ and $n\ge1$,
\begin{align}
 \frac{\normM{\widehat{\mathbf a}_n-\mathbf a_n^\star}}{\normM{\mathbf a_0}}
 &\le B_n:=h\delta\widehat q q_\star F_n(\widehat q,q_\star)
 \le nh\delta,\label{eq:rollbound}\\
 F_n(x,y)&:=\sum_{j=0}^{n-1}x^{n-1-j}y^j
 =\begin{cases}(x^n-y^n)/(x-y),&x\ne y,\\n x^{n-1},&x=y.
 \end{cases}\label{eq:Fn}
\end{align}
\end{theorem}
\begin{proof}
The resolvent identity gives
\[
 (\mathbf I+h\widetilde{\widehat{\mathbf A}})^{-1}-(\mathbf I+h\widetilde{\mathbf A}^\star)^{-1}
 =h(\mathbf I+h\widetilde{\widehat{\mathbf A}})^{-1}
 (\widetilde{\mathbf A}^\star-\widetilde{\widehat{\mathbf A}})(\mathbf I+h\widetilde{\mathbf A}^\star)^{-1},
\]
and the similarity relation~\eqref{eq:similarity} with the contraction bound~\eqref{eq:contraction} for both operators proves Eq.~\eqref{eq:stepbound}. The error $\mathbf e_n:=\widehat{\mathbf a}_n-\mathbf a_n^\star$ satisfies
\[
 \mathbf e_{n+1}=\Phi_h(\widehat{\mathbf A})\mathbf e_n+
 \bigl[\Phi_h(\widehat{\mathbf A})-\Phi_h(\mathbf A^\star)\bigr]\mathbf a_n^\star.
\]
Since $\normM{\mathbf a_n^\star}\le q_\star^n\normM{\mathbf a_0}$ and $\mathbf e_0=\mathbf 0$, iteration proves Eq.~\eqref{eq:rollbound}. Both contraction factors are at most one, so that $F_n\le n$.
\end{proof}

\begin{corollary}[Block errors after assembly]
\label{cor:blocks}
Let the reference and the generated assembly~\eqref{eq:assembly} use the same blocks $\mathcal K=\mathcal K_{\rm d}\cup\mathcal K_{\rm c}$ and the same weights $\gamma_j$, with $\gamma_j\ge0$ for $j\in\mathcal K_{\rm d}$, and let $\delta_j:=\|\mathbf M^{-1/2}(\widehat{\mathbf A}_j-\mathbf A_j^\star)\mathbf M^{-1/2}\|_2$. Then $\delta_\gamma:=\|\widetilde{\widehat{\mathbf A}}_\gamma-\widetilde{\mathbf A}_\gamma^\star\|_2$ satisfies
\begin{equation}
 \delta_\gamma\le\Delta_\gamma:=\sum_{j\in\mathcal K}|\gamma_j|\,\delta_j.
 \label{eq:blockerror}
\end{equation}
If $\widetilde{\widehat{\mathbf A}}_j\succeq\widehat\beta_j\mathbf I$ for every $j\in\mathcal K_{\rm d}$, an admissible coercivity constant of the generated assembly is
\begin{equation}
 \widehat\beta_\gamma=\sum_{j\in\mathcal K_{\rm d}}\gamma_j\widehat\beta_j,
 \label{eq:blockcoercivity}
\end{equation}
and the same holds for the reference. Replacing $\delta$ by $\Delta_\gamma$ in Eq.~\eqref{eq:rollbound} yields a bound determined by the individual block errors.
\end{corollary}
\begin{proof}
Equation~\eqref{eq:blockerror} is the triangle inequality. Equation~\eqref{eq:blockcoercivity} follows by adding the lower bounds of the quadratic forms, since skew symmetry removes the conservative blocks from the symmetric part, and $B_n$ increases with $\delta$.
\end{proof}

\begin{corollary}[Rollout bound for implicit midpoint]
\label{cor:midpoint}
Let $\widehat{\mathbf C}$ and $\mathbf C^\star$ be skew symmetric, and let $\delta:=\|\widetilde{\widehat{\mathbf C}}-\widetilde{\mathbf C}^\star\|_2$. The rollouts $\widehat{\mathbf a}_{n+1}=\mathbf Q_h(\widehat{\mathbf C})\widehat{\mathbf a}_n$ and $\mathbf a^\star_{n+1}=\mathbf Q_h(\mathbf C^\star)\mathbf a^\star_n$ of Eq.~\eqref{eq:midpoint} with identical initial conditions $\mathbf a_0\ne\mathbf 0$ satisfy
\begin{equation}
 \|\mathbf Q_h(\widehat{\mathbf C})-\mathbf Q_h(\mathbf C^\star)\|_{\mathbf M\to\mathbf M}\le h\delta,
 \qquad
 \frac{\normM{\widehat{\mathbf a}_n-\mathbf a_n^\star}}{\normM{\mathbf a_0}}\le nh\delta .
 \label{eq:midbound}
\end{equation}
\end{corollary}
\begin{proof}
Since $\mathbf M^{1/2}\mathbf Q_h(\mathbf C)\mathbf M^{-1/2}=2(\mathbf I+\tfrac h2\widetilde{\mathbf C})^{-1}-\mathbf I$, the resolvent identity gives
\[
 \mathbf M^{1/2}\bigl[\mathbf Q_h(\widehat{\mathbf C})-\mathbf Q_h(\mathbf C^\star)\bigr]\mathbf M^{-1/2}
 =h(\mathbf I+\tfrac h2\widetilde{\widehat{\mathbf C}})^{-1}(\widetilde{\mathbf C}^\star-\widetilde{\widehat{\mathbf C}})(\mathbf I+\tfrac h2\widetilde{\mathbf C}^\star)^{-1}.
\]
Both inverses have norm at most one by the argument for Eq.~\eqref{eq:contraction} with $\beta=0$, which proves the first bound. The error $\mathbf e_n:=\widehat{\mathbf a}_n-\mathbf a_n^\star$ satisfies $\mathbf e_{n+1}=\mathbf Q_h(\widehat{\mathbf C})\mathbf e_n+[\mathbf Q_h(\widehat{\mathbf C})-\mathbf Q_h(\mathbf C^\star)]\mathbf a_n^\star$, and both maps are isometries in the mass norm by Eq.~\eqref{eq:midpoint}. Hence $\normM{\mathbf e_{n+1}}\le\normM{\mathbf e_n}+h\delta\normM{\mathbf a_0}$, and $\mathbf e_0=\mathbf 0$ proves the second bound.
\end{proof}

Unlike the backward Euler bound, Eq.~\eqref{eq:midbound} contains no contraction factor. Without dissipation, the operator error is not damped, and the error bound grows linearly in the number of steps. Regarding the scope of the estimates, Theorem~\ref{thm:error} and Corollaries~\ref{cor:blocks} and~\ref{cor:midpoint} are conditional perturbation estimates for a realized generated operator, not bounds on the statistical error of training, and the size of the bounds depends on the accuracy of the generators.

\begin{remark}[Role of the estimates]
\label{rem:apriori}
The perturbations $\delta$ and $\delta_j$ involve the reference blocks, which are unknown for a new observation. Theorem~\ref{thm:error} and Corollaries~\ref{cor:blocks} and~\ref{cor:midpoint} are therefore a priori estimates rather than computable error certificates for an individual prediction. The role of the estimates in this work is to show that the assembly and the time integration do not amplify the block errors beyond the explicit factor $nh$, so that the accuracy of the predicted solution is controlled by the accuracy of the individual blocks. The estimates concern linear operators, and the nonlinear porous medium and Navier--Stokes examples are outside the scope of the estimates.
\end{remark}

Since the reference blocks are known for the test instances, the bounds can nevertheless be checked numerically. We evaluate the bounds on the linear examples with the reference blocks of the 200 test instances and the eight generated samples of each instance, namely the advection equation of \ref{Sec:ex2} with Eq.~\eqref{eq:midbound}, and the two- and three-dimensional \ac{ADR} equations of Secs.~\ref{Sec:ex5} and~\ref{Sec:ex10} with Eq.~\eqref{eq:rollbound}, for both $\delta$ and the sum of the block errors $\Delta_\gamma$ of Eq.~\eqref{eq:blockerror}. The coercivity constants are the smallest eigenvalues of the symmetric parts of $\widetilde{\widehat{\mathbf A}}$ and $\widetilde{\mathbf A}^\star$.

Regarding the results, all 1,600 rollouts of each example satisfy both bounds at every one of the ten time steps up to $t=0.5$ (Fig.~\ref{fig:bounds}). The bounds grow with time, whereas the \ac{ADR} errors decrease after an initial rise, since dissipation damps the error inherited from earlier steps. For advection (Fig.~\ref{fig:bounds_adv}), the median ratio of the error at $t=0.5$ to the bound is 0.37, since without dissipation the operator error accumulates almost linearly, as Eq.~\eqref{eq:midbound} states. For \ac{ADR}, the median ratios are 0.019 in two (Fig.~\ref{fig:bounds_adr2d}) and 0.056 in three dimensions (Fig.~\ref{fig:bounds_adr3d}), since the bound combines the largest perturbation over all directions with the smallest decay rate $\widehat\beta$. The sum of the block errors exceeds $\delta$ by median factors of 1.57 and 1.33, so that bounding the assembled operator by the individual blocks costs less than a factor of two.

\begin{figure}[!htbp]
\centering
\begin{subfigure}[t]{0.33\linewidth}
\centering
\includegraphics[width=\linewidth]{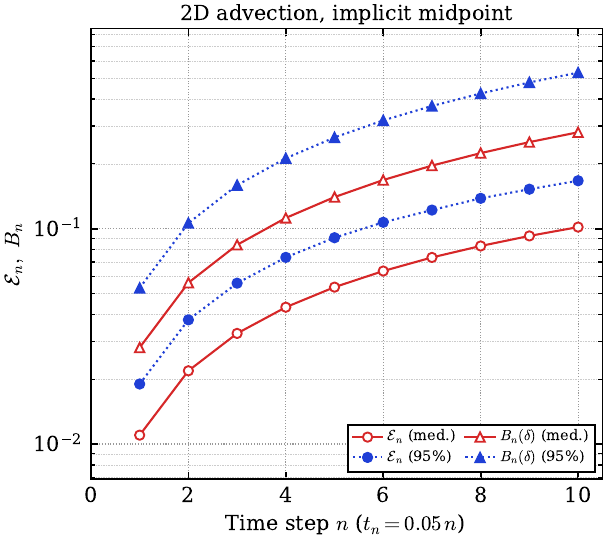}
\caption{Advection (2D)}
\label{fig:bounds_adv}
\end{subfigure}\hfill
\begin{subfigure}[t]{0.33\linewidth}
\centering
\includegraphics[width=\linewidth]{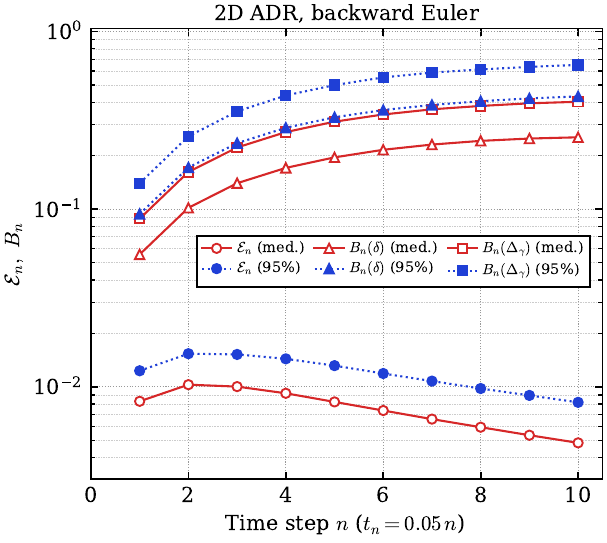}
\caption{\ac{ADR} (2D)}
\label{fig:bounds_adr2d}
\end{subfigure}\hfill
\begin{subfigure}[t]{0.33\linewidth}
\centering
\includegraphics[width=\linewidth]{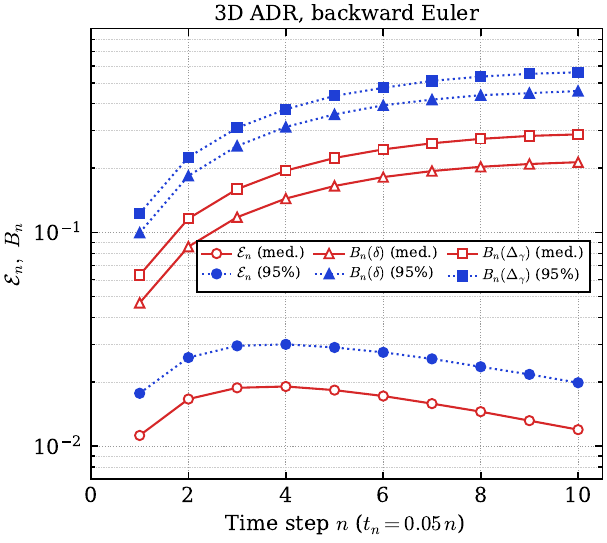}
\caption{\ac{ADR} (3D)}
\label{fig:bounds_adr3d}
\end{subfigure}

\medskip
\includegraphics[width=0.75\linewidth]{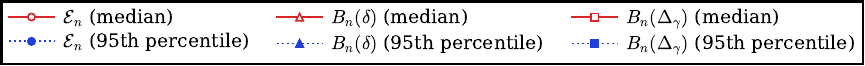}
\caption{\textbf{Rollout errors and bounds} for (a) advection with Corollary~\ref{cor:midpoint} and (b, c) the two- and three-dimensional \ac{ADR} equations with Theorem~\ref{thm:error}. Circles show the error, triangles the bound with $\delta$, and squares the bound with $\Delta_\gamma$. Solid lines are medians and dotted lines 95th percentiles over the 1,600 rollouts.}
\label{fig:bounds}
\end{figure}

\section{Experimental details and additional results}
\label{app:details}

This appendix collects the details of the experiments of Sec.~\ref{Sec:numerical_experiments}. \ref{app:data} describes the data, the training of the generators, and the layout of the figures, \ref{app:dpde} describes the DiffusionPDE baseline, \ref{app:transfer} describes the transfer of the reaction block used in the porous medium problem, and \ref{app:figures} reports the problems with a single generated block and collects the figures that are not shown in the main text.

\subsection{Data, training, and figures}
\label{app:data}

All problems use real Fourier trial spaces without the constant mode, except for the porous medium problem, which retains the constant mode. The coefficients are random fields: the diffusion coefficient is the exponential of a smooth Fourier field with up to three localized Gaussian inclusions, the incompressible velocities are curls of random stream functions in two and of random vector potentials in three dimensions, the reaction coefficient is the exponential of a random Fourier field, the compressible drift is the gradient of a random potential, and the forcing is a Gaussian random field with algebraically decaying Fourier variances. All parameters of the random field distributions are included in the code, which is available upon request. Velocities and drifts are observed componentwise. Table~\ref{tab:data_settings} lists the data sets, the observation settings, the accuracy of each generated block, and the training time of the generator of each block. Regarding the training, all generators are trained with AdamW at the learning rate $2\times10^{-4}$, the task loss weight $\lambda_{\rm task}=50$, and an exponential moving average of the weights. The batch size and the number of epochs are 128 and 400 in two dimensions and 64 and 300 in three dimensions.

\begin{table}[!htbp]
\footnotesize
\renewcommand{\arraystretch}{1.2}
\setlength{\tabcolsep}{3pt}
\centering
\caption{Data settings, relative error of the mean of eight generated blocks in the Frobenius norm, and training time of each generator. The three-dimensional advection block is exact.}
\label{tab:data_settings}
\begin{tabular}{llcccccc}
\toprule
Dimension & Block & Grid & $r$ & Train / Val / Test & Sensors & Error [\%] & Training [h] \\
\midrule
\multirow{5}{*}{2D}
& Diffusion ($k$) & $64^2$ & 80 & 20,000 / 2,000 / 2,000 & 205 & 1.82 & 1.90 \\
& Advection ($\mathbf b$) & $64^2$ & 80 & 20,000 / 2,000 / 2,000 & 205 & 6.66 & 4.19 \\
& Reaction ($\mu$) & $64^2$ & 80 & 20,000 / 2,000 / 2,000 & 205 & 5.36 & 3.65 \\
& Drift ($\mathbf V$) & $64^2$ & 81 & 20,000 / 2,000 / 2,000 & 205 & 2.12 & 2.27 \\
& Forcing ($f$) & $64^2$ & 80 & 100,000 / 2,000 / 2,000 & 205 & 12.54 & 0.59 \\
\midrule
\multirow{2}{*}{3D}
& Diffusion ($k$) & $32^3$ & 124 & 20,000 / 2,000 / 2,000 & 1,638 & 2.66 & 3.60 \\
& Reaction ($\mu$) & $32^3$ & 124 & 20,000 / 2,000 / 2,000 & 1,638 & 13.90 & 3.57 \\
\bottomrule
\end{tabular}
\end{table}

In the figures of the solutions, the top row (a) shows the coefficient fields and the sparse noisy observations of the fields, where vector fields are shown by the magnitude. The middle part (b) shows the reference, the predictions, and the absolute errors of the predictions at the output times. In two dimensions, the three solutions of each time share one color scale and the two errors one logarithmic scale, and the percentages are the relative $L^2$ errors of the shown fields. In three dimensions, the fields are shown by isosurfaces: the solutions by $u=\pm\frac12\max|u_{\rm ref}(\cdot,t)|$ in two colors of a diverging colormap that differs between the problems, the absolute differences by half of the maximum difference, and the coefficients by the 80th percentile of each coefficient, with the level values given in the panels. In three dimensions, the percentages are the relative $L^2$ errors over the whole volume. The bottom row shows (c) the relative $L^2$ error averaged over the test instances and (d) the energy $\frac12\|u\|_{L^2}^2$ of the shown instance, averaged over the eight samples of each method, where DiffusionPDE is available only at the trained output times.

\subsection{DiffusionPDE baseline}
\label{app:dpde}

We use our implementation of DiffusionPDE with observation guidance, with one model for each output time~\cite{huang2024diffusionpde}. As in the original method, each DiffusionPDE model learns the joint distribution of the input fields and the solution at a single time. For a problem with output times $t_1,\ldots,t_K$, we therefore train $K$ models, and the model for the output time $t_k$ generates the multichannel image on the $64\times64$ grid
\begin{equation}
 \mathbf X_k=\bigl[\xi,\ u(\cdot,0),\ u(\cdot,t_k)\bigr],\qquad k=1,\ldots,K,
 \label{eq:dpde_stack}
\end{equation}
where $\xi$ denotes all coefficient components of the problem and positive coefficients are represented by the logarithms of the coefficients. The training images are computed by the reference solver from the same coefficient distributions, sensors, noise levels, and initial states as for Lego-Diffusion. Each model is an unconditional \ac{EDM} with the preconditioning~\eqref{eq:edm_preconditioner} and a U-Net with $1.86\times10^7$ parameters, trained for 100 epochs on 20,000 such images. A DiffusionPDE model does not step in time. The model returns the solution only at the trained output time, and a solution at any other time requires another model.

At inference, the Heun sampler with 100 steps is guided by the observations as in DiffusionPDE. After each step, the state is moved along the negative gradient of $\zeta_c\|\mathbf m\odot(\widehat\xi-\mathbf y)\|_2+\zeta_0\|\widehat u(\cdot,0)-u_0\|_2$, where $\widehat\xi$ and $\widehat u(\cdot,0)$ are the corresponding channels of the denoised estimate, $(\mathbf y,\mathbf m)$ are the sparse coefficient observations, and $u_0$ is the known initial state. The weights $\zeta_c,\zeta_0\in\{1,10,10^2,10^3\}$ are selected for each model by a grid search on validation instances. The \ac{PDE} residual is not used as guidance, since the residual cannot be evaluated between the initial time and an output time separated by many time steps. Since separately trained DiffusionPDE models cannot be combined, $K$ models are trained for every problem, including each assembled problem, and the reported training and inference times of DiffusionPDE are summed over the $K$ models.

In three dimensions, one DiffusionPDE model per problem is trained for the final time $t_4=0.5$ only. The three-dimensional model uses a U-Net of the same design with $1.04\times10^7$ parameters, trained for 30 epochs on 20,000 volumes. The velocity of the advection problems, which is exact in both methods, is a fully known channel and is guided like the initial state.

\subsection{Transfer of the reaction block to the porous medium trial space}
\label{app:transfer}

The reaction generator was trained in the 80 Fourier modes on $[0,2\pi)^2$, whereas the porous medium trial space also contains the constant mode. A generated reaction block therefore enters the porous medium problem through an explicit linear transfer between the two trial spaces. Let $\psi_1,\ldots,\psi_{289}$ be the trigonometric fields with $\|\mathbf k\|_\infty\le8$, and let $\mathbf B_{\rm F}$ and $\mathbf B_{\rm P}$ be the matrices whose $m$th columns are the vectorized reaction blocks $\int\psi_m\phi_i\phi_j\,d\mathbf x$ assembled with $\psi_m$ in the Fourier and in the porous medium trial space, respectively. The transfer is
\begin{equation}
 T(\mathbf A_R):=\operatorname{mat}\bigl(\mathbf B_{\rm P}\,\mathbf B_{\rm F}^{+}\operatorname{vec}(\mathbf A_R)\bigr),
 \label{eq:pme_transfer}
\end{equation}
where $^+$ denotes the pseudoinverse. Every reaction block of a coefficient $\mu$ is a combination of the columns of $\mathbf B_{\rm F}$ with the Fourier coefficients of $\mu$ as weights, since the products $\phi_i\phi_j$ contain only frequencies with $\|\mathbf k\|_\infty\le8$, and the columns are linearly independent.

As a consequence, $T$ is exact on the range of $\mathbf B_{\rm F}$, that is, on all blocks of multiplication type, and on the clean test blocks the transferred and directly assembled blocks agree to the single-precision rounding of the data. In contrast, a generated block need not lie in the range of $\mathbf B_{\rm F}$. The relative distance of a generated block from the range is 3.8\% in the median and at most 10\% over the 1,600 test samples, and Eq.~\eqref{eq:pme_transfer} applies the same $T$, which first projects the block onto the multiplication blocks in the least-squares sense. The transfer is not proved to preserve positive definiteness, but all 1,600 transferred samples are symmetric and positive definite, with smallest eigenvalue 0.176.

\subsection{Single-block problems and additional figures}
\label{app:figures}\label{Sec:ex1}\label{Sec:ex2}

To test each generator separately, we consider the diffusion equation $\partial_t u=\nabla\cdot(k\nabla u)$, which contains only the diffusion block, and the pure advection equation $\partial_t u+\mathbf b\cdot\nabla u=0$, which contains only the advection block. The mean relative errors of the generated blocks are 1.82\% for diffusion and 6.66\% for advection (Table~\ref{tab:data_settings}).

For the diffusion equation, the Lego-Diffusion error stays below 2\% up to $t=0.5$, whereas the DiffusionPDE error grows from 1.46\% at $t=0.05$ to 14.71\% at $t=0.5$ (Table~\ref{tab:example1}, Fig.~\ref{fig:ex1}). Lego-Diffusion integrates the dynamics with a standard time stepper, so that by Eq.~\eqref{eq:rollout_summary} the block error affects the solution at most linearly in time. For the pure advection equation, the operator error is not damped, and the bound of Corollary~\ref{cor:midpoint} grows linearly in time. Accordingly, the error grows from 0.80\% at $t=0.05$ to 7.38\% at $t=0.5$ but remains below the DiffusionPDE error at all output times (Fig.~\ref{fig:ex2}).

Independently of the accuracy, every generated sample of the diffusion and advection blocks has the structure of Sec.~\ref{Sec:coordinates}. Over the 1,600 generated test samples of the diffusion block, eight for each of 200 observations, the smallest eigenvalue is 13.9, and the advection samples satisfy $\widehat{\mathbf A}_A+\widehat{\mathbf A}_A^\top=\mathbf 0$ exactly. As a consequence, implicit midpoint conserves the energy of every advection rollout, and the largest relative change of the energy over all test instances and samples is $2.6\times10^{-15}$, the level of rounding error.

In addition, Figs.~\ref{fig:ex1}--\ref{fig:ex9} show the problems of Sec.~\ref{Sec:2d} whose figures are not included in the main text, and Fig.~\ref{fig:uq_ablation} shows the effect of the sensor fraction and of the observation noise on the calibrated intervals. For each setting of Fig.~\ref{fig:uq_ablation}, the diffusion and advection generators are retrained on the same clean coefficient fields with the new observations, eight samples are generated per instance, and the calibration is repeated. The raw coverage lies between 95.7\% and 98.2\% in all settings, above the nominal 95\% of the raw interval.

\begin{figure}[!htbp]
\centering
\includegraphics[width=\linewidth]{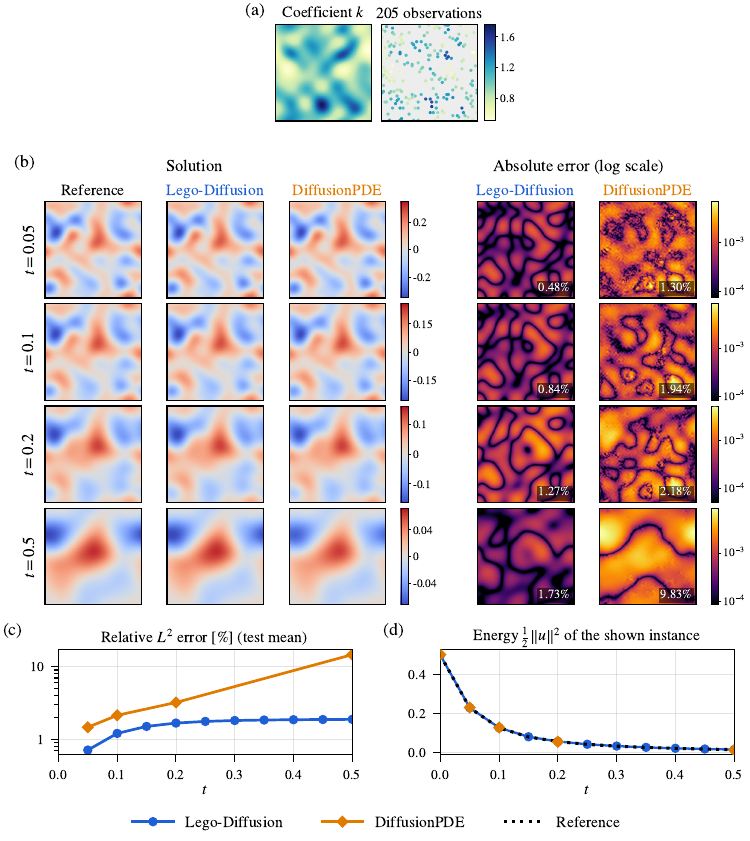}
\caption{\textbf{Diffusion equation} on $[0,2\pi)^2$ with a generated diffusion block. Shown is the test instance with the median Lego-Diffusion error at the final time: (a) coefficients and sensor observations; (b) reference, predictions of both methods, and absolute errors at the output times; (c) error averaged over the test instances; (d) energy of the solutions.}
\label{fig:ex1}
\end{figure}

\begin{figure}[!htbp]
\centering
\includegraphics[width=\linewidth]{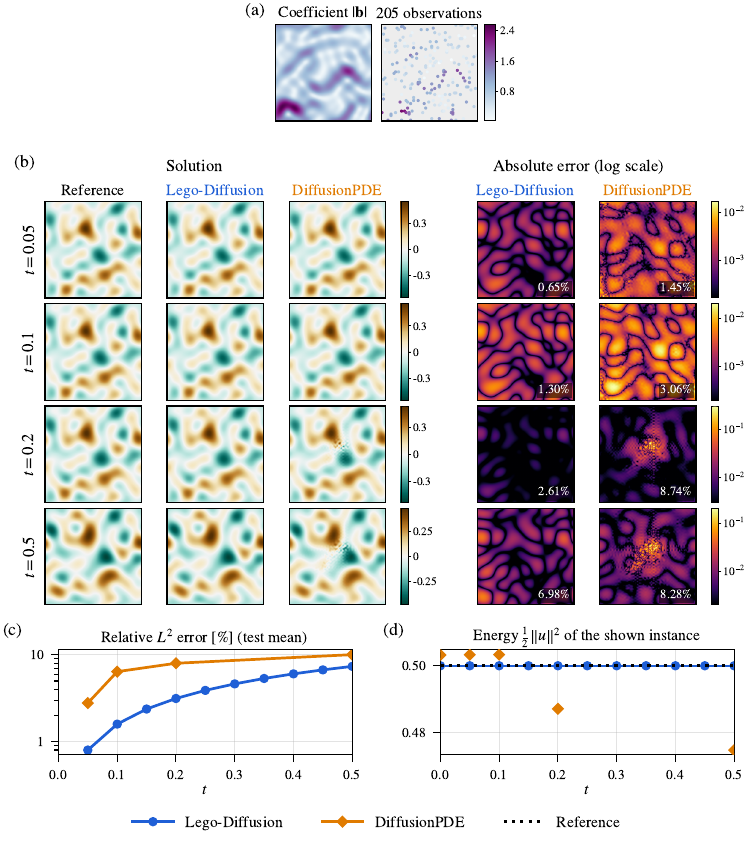}
\caption{\textbf{Pure advection equation} on $[0,2\pi)^2$ with a generated advection block, integrated by implicit midpoint, which conserves the energy of every sample. Shown is the test instance with the median Lego-Diffusion error at the final time: (a) coefficients and sensor observations; (b) reference, predictions of both methods, and absolute errors at the output times; (c) error averaged over the test instances; (d) energy of the solutions.}
\label{fig:ex2}
\end{figure}

\begin{figure}[!htbp]
\centering
\includegraphics[width=\linewidth]{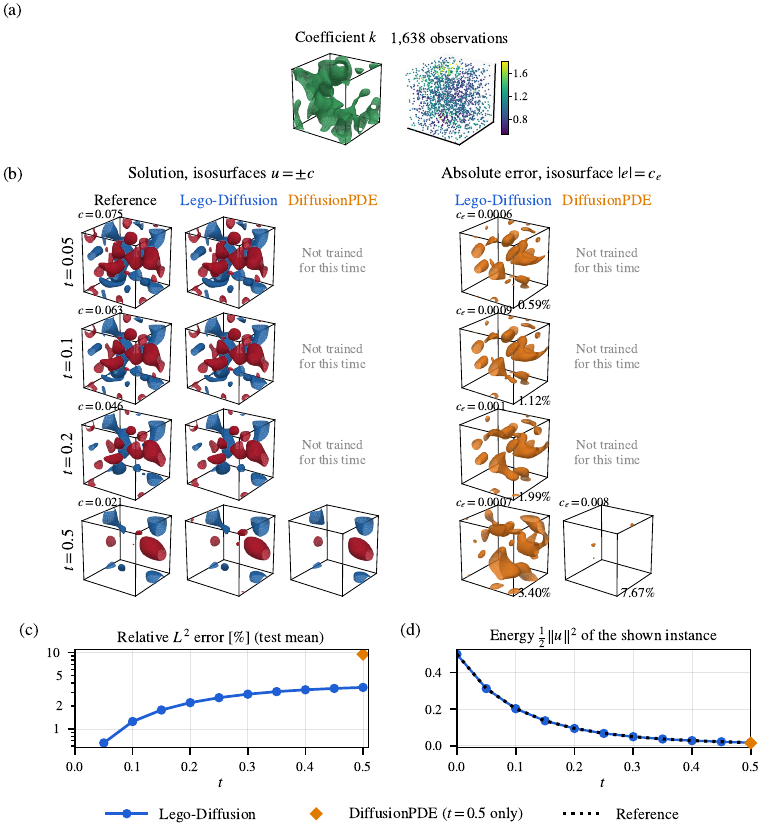}
\caption{\textbf{Three-dimensional diffusion equation} on $[0,2\pi)^3$ with a generated diffusion block. Shown is the test instance with the median Lego-Diffusion error at the final time: (a) isosurfaces of the coefficients and sensor observations; (b) isosurfaces of the solutions and absolute errors, where DiffusionPDE is trained for $t=0.5$ only; (c) error averaged over the test instances; (d) energy of the solutions.}
\label{fig:ex8}
\end{figure}

\begin{figure}[!htbp]
\centering
\includegraphics[width=\linewidth]{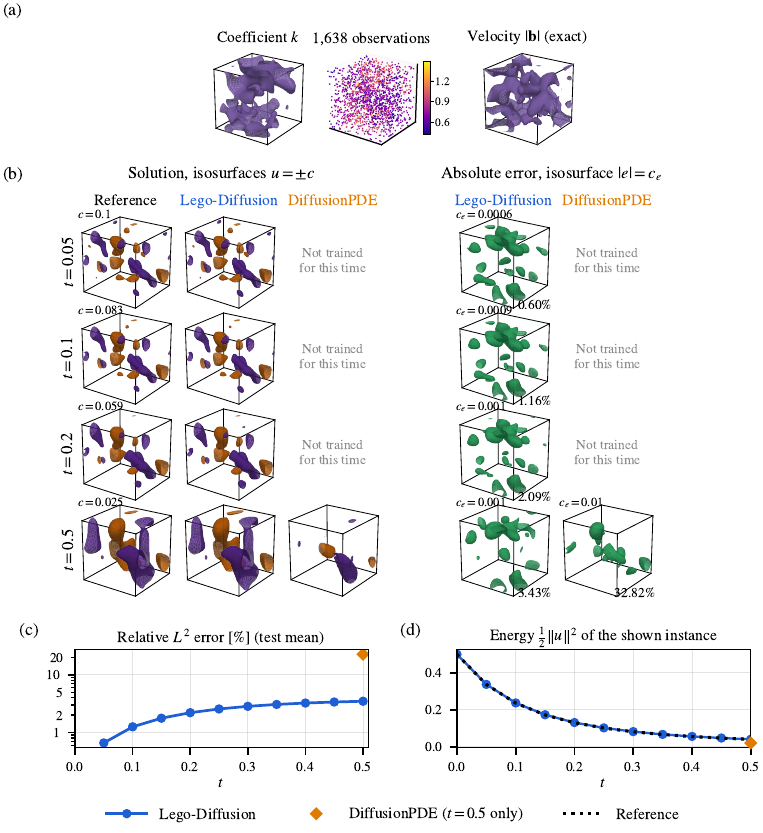}
\caption{\textbf{Three-dimensional advection--diffusion equation} on $[0,2\pi)^3$ with a generated diffusion block and the exact advection block. Shown is the test instance with the median Lego-Diffusion error at the final time: (a) isosurfaces of the coefficients and sensor observations; (b) isosurfaces of the solutions and absolute errors, where DiffusionPDE is trained for $t=0.5$ only; (c) error averaged over the test instances; (d) energy of the solutions.}
\label{fig:ex9}
\end{figure}

\begin{figure}[!htbp]
\centering
\includegraphics[width=\linewidth]{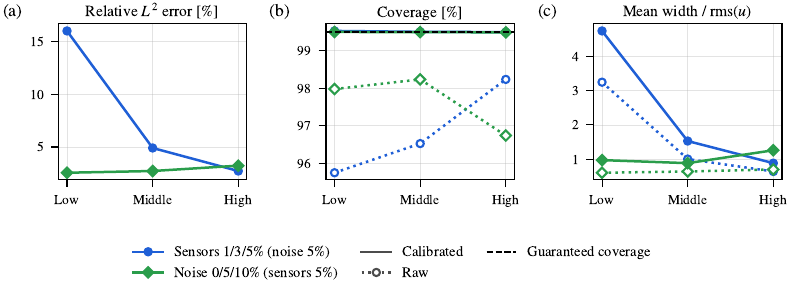}
\caption{\textbf{Advection--diffusion equation: effect of the observations} at $t=0.5$ on (a) the error, (b) the coverage, and (c) the relative width. Circles vary the sensor fraction (1\%, 3\%, 5\%) and diamonds the noise level (0\%, 5\%, 10\%). Solid lines are calibrated and dotted lines raw intervals.}
\label{fig:uq_ablation}
\end{figure}

\clearpage
\bibliographystyle{elsarticle-num}
\bibliography{refs}

@string{ICLR = {International Conference on Learning Representations}}

@string{NeurIPS = {Advances in Neural Information Processing Systems}}

@article{hu2024energetic,
  title={Energetic variational neural network discretizations of gradient flows},
  author={Hu, Ziqing and Liu, Chun and Wang, Yiwei and Xu, Zhiliang},
  journal={SIAM Journal on Scientific Computing},
  volume={46},
  number={4},
  pages={A2528--A2556},
  year={2024},
  publisher={SIAM}
}

@article{greydanus2019hamiltonian,
  title={Hamiltonian neural networks},
  author={Greydanus, Samuel and Dzamba, Misko and Yosinski, Jason},
  journal={Advances in neural information processing systems},
  volume={32},
  year={2019}
}

@article{cranmer2020lagrangian,
  title={Lagrangian neural networks},
  author={Cranmer, Miles and Greydanus, Sam and Hoyer, Stephan and Battaglia, Peter and Spergel, David and Ho, Shirley},
  journal={arXiv preprint arXiv:2003.04630},
  year={2020}
}

@article{sosanya2022dissipative,
  title={Dissipative hamiltonian neural networks: Learning dissipative and conservative dynamics separately},
  author={Sosanya, Andrew and Greydanus, Sam},
  journal={arXiv preprint arXiv:2201.10085},
  year={2022}
}

@article{desai2021port,
  title={Port-Hamiltonian neural networks for learning explicit time-dependent dynamical systems},
  author={Desai, Shaan and Mattheakis, Marios and Sondak, David and Protopapas, Pavlos and Roberts, Stephen},
  journal={arXiv preprint arXiv:2107.08024},
  year={2021}
}

@article{zhang2022gfinns,
  title={GFINNs: GENERIC formalism informed neural networks for deterministic and stochastic dynamical systems},
  author={Zhang, Zhen and Shin, Yeonjong and Em Karniadakis, George},
  journal={Philosophical Transactions of the Royal Society A},
  volume={380},
  number={2229},
  pages={20210207},
  year={2022},
  publisher={The Royal Society}
}

@article{bouziani2024structure,
  title={Structure-preserving operator learning},
  author={Bouziani, Nacime and Boull{\'e}, Nicolas},
  journal={arXiv preprint arXiv:2410.01065},
  year={2024}
}

@article{eidnes2024pseudo,
  title={Pseudo-Hamiltonian neural networks for learning partial differential equations},
  author={Eidnes, S{\o}lve and Lye, Kjetil Olsen},
  journal={Journal of Computational Physics},
  volume={500},
  pages={112738},
  year={2024},
  publisher={Elsevier}
}

@book{shen2011spectral,
  title={Spectral methods: algorithms, analysis and applications},
  author={Shen, Jie and Tang, Tao and Wang, Li-Lian},
  volume={41},
  year={2011},
  publisher={Springer Science \& Business Media}
}

@book{canuto2006spectral,
  title={Spectral methods: fundamentals in single domains},
  author={Canuto, Claudio and Hussaini, M Youssuff and Quarteroni, Alfio and Zang, Thomas A},
  year={2006},
  publisher={Springer}
}

@article{hairer2006structure,
  title={Structure-preserving algorithms for ordinary differential equations},
  author={Hairer, Ernst and Lubich, Christian and Wanner, Gerhard},
  journal={Geometric numerical integration},
  volume={31},
  year={2006},
  publisher={Springer-Verlag Berlin}
}

@book{sanz2018numerical,
  title={Numerical hamiltonian problems},
  author={Sanz-Serna, Jesus-Maria and Calvo, Mari-Paz},
  volume={7},
  year={2018},
  publisher={Courier Dover Publications}
}

@article{raissi2019physics,
  title={{Physics-Informed Neural Networks: A Deep Learning Framework for Solving Forward and Inverse Problems Involving Nonlinear Partial Differential Equations}},
  author={Raissi, Maziar and Perdikaris, Paris and Karniadakis, George E},
  journal={{Journal of Computational Physics}},
  volume={378},
  pages={686--707},
  year={2019},
  publisher={Elsevier}
}

@article{karniadakis2021physics,
  title={{Physics-Informed Machine Learning}},
  author={Karniadakis, George Em and Kevrekidis, Ioannis G and Lu, Lu and Perdikaris, Paris and Wang, Sifan and Yang, Liu},
  journal={{Nature Reviews Physics}},
  volume={3},
  number={6},
  pages={422--440},
  year={2021},
  publisher={Nature Publishing Group}
}

@article{lu2022multifidelity,
  title={{Multifidelity Deep Neural Operators for Efficient Learning of Partial Differential Equations with Application to Fast Inverse Design of Nanoscale Heat Transport}},
  author={Lu, Lu and Pestourie, Rapha{\"e}l and Johnson, Steven G and Romano, Giuseppe},
  journal={{Physical Review Research}},
  volume={4},
  number={2},
  pages={023210},
  year={2022},
  publisher={APS}
}

@book{hughes2003finite,
  title={{The Finite Element Method: Linear Static and Dynamic Finite Element Analysis}},
  author={Hughes, Thomas JR},
  year={2003},
  publisher={Courier Corporation}
}

@book{leveque2007finite,
  title={{Finite Difference Methods for Ordinary and Partial Differential Equations: Steady-State and Time-Dependent Problems}},
  author={LeVeque, Randall J},
  year={2007},
  publisher={SIAM}
}

@article{lu2021learning,
  title={{Learning Nonlinear Operators via DeepONet Based on the Universal Approximation Theorem of Operators}},
  author={Lu, Lu and Jin, Pengzhan and Pang, Guofei and Zhang, Zhongqiang and Karniadakis, George Em},
  journal={{Nature Machine Intelligence}},
  volume={3},
  number={3},
  pages={218--229},
  year={2021},
  publisher={Nature Publishing Group UK London}
}

@article{lu2021deepxde,
  title={{DeepXDE: A Deep Learning Library for Solving Differential Equations}},
  author={Lu, Lu and Meng, Xuhui and Mao, Zhiping and Karniadakis, George Em},
  journal={{SIAM Review}},
  volume={63},
  number={1},
  pages={208--228},
  year={2021},
  publisher={SIAM}
}

@inproceedings{li2020fourier,
  title={{Fourier Neural Operator for Parametric Partial Differential Equations}},
  author={Li, Zongyi and Kovachki, Nikola and Azizzadenesheli, Kamyar and Liu, Burigede and Bhattacharya, Kaushik and Stuart, Andrew and Anandkumar, Anima},
  booktitle={International Conference on Learning Representations},
  year={2021}
}

@article{kovachki2023neural,
  title={{Neural Operator: Learning Maps Between Function Spaces with Applications to PDEs}},
  author={Kovachki, Nikola and Li, Zongyi and Liu, Burigede and Azizzadenesheli, Kamyar and Bhattacharya, Kaushik and Stuart, Andrew and Anandkumar, Anima},
  journal={Journal of Machine Learning Research},
  volume={24},
  number={89},
  pages={1--97},
  year={2023}
}

@article{you2022nonlocal,
  title={{Nonlocal Kernel Network (NKN): A Stable and Resolution-Independent Deep Neural Network}},
  author={You, Huaiqian and Yu, Yue and D'Elia, Marta and Gao, Tian and Silling, Stewart},
  journal={{Journal of Computational Physics}},
  volume={469},
  pages={111536},
  year={2022},
  publisher={Elsevier}
}

@article{cao2024laplace,
  title={{Laplace Neural Operator for Solving Differential Equations}},
  author={Cao, Qianying and Goswami, Somdatta and Karniadakis, George Em},
  journal={{Nature Machine Intelligence}},
  volume={6},
  number={6},
  pages={631--640},
  year={2024},
  publisher={Nature Publishing Group UK London}
}

@article{howard2023multifidelity,
  title={{Multifidelity Deep Operator Networks for Data-Driven and Physics-Informed Problems}},
  author={Howard, Amanda A and Perego, Mauro and Karniadakis, George Em and Stinis, Panos},
  journal={{Journal of Computational Physics}},
  volume={493},
  pages={112462},
  year={2023},
  publisher={Elsevier}
}

@techreport{stevens2020ai,
  title={{AI for Science: Report on the Department of Energy (DOE) Town Halls on Artificial Intelligence (AI) for Science}},
  author={Stevens, Rick and Taylor, Valerie and Nichols, Jeff and Maccabe, Arthur Barney and Yelick, Katherine and Brown, David},
  year={2020},
  institution={Argonne National Laboratory (ANL), Argonne, IL (United States)}
}

@article{winovich2026active,
  title={{Active Operator Learning with Predictive Uncertainty Quantification for Partial Differential Equations}},
  author={Winovich, Nick and Daneker, Mitchell and Lu, Lu and Lin, Guang},
  journal={{Journal of Computational Physics}},
  pages={114791},
  year={2026},
  publisher={Elsevier}
}

@article{kong2026ultra,
  title={{Ultra Fast PDE Solving via Physics Guided Few-Step Diffusion}},
  author={Kong, Cindy Xiangrui and Wang, Yueqi and Zheng, Haoyang and Luo, Weijian and Lin, Guang},
  journal={{arXiv Preprint arXiv:2602.03627}},
  year={2026}
}

@inproceedings{huang2024diffusionpde,
  title={{DiffusionPDE: Generative PDE-Solving Under Partial Observation}},
  author={Huang, Jiahe and Yang, Guandao and Wang, Zichen and Park, Jeong Joon},
  booktitle=NeurIPS,
  volume={37},
  pages={130291--130323},
  year={2024}
}

@inproceedings{karras2022elucidating,
  title={Elucidating the Design Space of Diffusion-Based Generative Models},
  author={Karras, Tero and Aittala, Miika and Aila, Timo and Laine, Samuli},
  booktitle=NeurIPS,
  volume={35},
  year={2022}
}

@inproceedings{song2021score,
  title={Score-Based Generative Modeling through Stochastic Differential Equations},
  author={Song, Yang and Sohl-Dickstein, Jascha and Kingma, Diederik P. and Kumar, Abhishek and Ermon, Stefano and Poole, Ben},
  booktitle={International Conference on Learning Representations},
  year={2021}
}

@article{vincent2011connection,
  title={A Connection Between Score Matching and Denoising Autoencoders},
  author={Vincent, Pascal},
  journal={Neural Computation},
  volume={23},
  number={7},
  pages={1661--1674},
  year={2011}
}

@article{zhang2026legonet,
  title={{LegONet}: Plug-and-Play Structure-Preserving Neural Operator Blocks for Compositional {PDE} Learning},
  author={Zhang, Jiahao and Wang, Yueqi and Lin, Guang},
  journal={arXiv preprint arXiv:2603.07882},
  year={2026}
}

@book{vovk2005algorithmic,
  title={Algorithmic Learning in a Random World},
  author={Vovk, Vladimir and Gammerman, Alexander and Shafer, Glenn},
  year={2005},
  publisher={Springer}
}

@article{lei2018distribution,
  title={Distribution-Free Predictive Inference for Regression},
  author={Lei, Jing and G'Sell, Max and Rinaldo, Alessandro and Tibshirani, Ryan J. and Wasserman, Larry},
  journal={Journal of the American Statistical Association},
  volume={113},
  number={523},
  pages={1094--1111},
  year={2018}
}

@article{angelopoulos2023conformal,
  title={Conformal Prediction: A Gentle Introduction},
  author={Angelopoulos, Anastasios N. and Bates, Stephen},
  journal={Foundations and Trends in Machine Learning},
  volume={16},
  number={4},
  pages={494--591},
  year={2023}
}

@article{mollaali2026padam,
  title={{pADAM: A Plug-and-Play All-in-One Diffusion Architecture for Multi-Physics Learning}},
  author={Mollaali, Amirhossein and Kim, Bongseok and Moya, Christian and Lin, Guang},
  journal={{arXiv Preprint arXiv:2603.16757}},
  year={2026}
}

@article{liu2026dilo,
  title={{DiLO: Decoupling Generative Priors and Neural Operators via Diffusion Latent Optimization for Inverse Problems}},
  author={Liu, Haibo and Lin, Guang},
  journal={{arXiv Preprint arXiv:2604.11375}},
  year={2026}
}

@article{wu2026diffinstruct,
  title={{Diff-Instruct with Diffused Reward: Towards Principled One-step Generator RL}},
  author={Wu, Junyi and Luo, Weijian and Zheng, Haoyang and Zhang, Ruizhe and Lin, Guang},
  journal={{arXiv Preprint arXiv:2605.24001}},
  year={2026}
}

@inproceedings{zheng2026ultrafast,
  title={{Ultra-Fast Language Generation via Discrete Diffusion Divergence Instruct}},
  author={Zheng, Haoyang and Liu, Xinyang and Kong, Cindy Xiangrui and Jiang, Nan and Hu, Zheyuan and Luo, Weijian and Deng, Wei and Lin, Guang},
  booktitle=ICLR,
  year={2026}
}

@article{wang2026generalized,
  title={{Generalized Discrete Diffusion with Self-Correction}},
  author={Wang, Linxuan and Wang, Ziyi and Bai, Yikun and Deng, Wei and Lin, Guang and Song, Qifan},
  journal={{arXiv Preprint arXiv:2603.02230}},
  year={2026}
}

@article{bai2026se3,
  title={{SE(3)-MeanFlow: Few-Step Protein Backbone Generation on Lie Groups}},
  author={Bai, Yikun and Lu, Binghang and Liu, Yikai and Akbari, Elaheh and Kolouri, Soheil and Wang, Linxuan and He, Ping and Wang, Shuchan and Zhang, Ruqi and Lin, Guang},
  journal={{arXiv Preprint arXiv:2607.27431}},
  year={2026}
}

@article{liu2023backdiff,
  title={{Backdiff: A Diffusion Model for Generalized Transferable Protein Backmapping}},
  author={Liu, Yikai and Chen, Ming and Lin, Guang},
  journal={{arXiv Preprint arXiv:2310.01768}},
  year={2023}
}

@article{liu2024exendiff,
  title={{ExEnDiff: An Experiment-Guided Diffusion Model for Protein Conformational Ensemble Generation}},
  author={Liu, Yikai and Yu, Zongxin and Lindsay, Richard J. and Lin, Guang and Chen, Ming and Sahoo, Abhilash and Hanson, Sonya M.},
  journal={{bioRxiv Preprint 10.1101/2024.10.04.616517}},
  year={2024}
}

@article{liu2024unbiasing,
  title={{Unbiasing Enhanced Sampling on a High-Dimensional Free Energy Surface with Deep Generative Model}},
  author={Liu, Yikai and Ghosh, Tushar K. and Lin, Guang and Chen, Ming},
  journal={{The Journal of Physical Chemistry Letters}},
  volume={15},
  number={14},
  pages={3938--3945},
  year={2024}
}

@article{moya2025conformalized,
  title={{Conformalized-DeepONet: A Distribution-Free Framework for Uncertainty Quantification in Deep Operator Networks}},
  author={Moya, Christian and Mollaali, Amirhossein and Zhang, Zecheng and Lu, Lu and Lin, Guang},
  journal={{Physica D: Nonlinear Phenomena}},
  volume={471},
  pages={134418},
  year={2025}
}

@article{mollaali2024conformalized,
  title={{Conformalized Prediction of Post-Fault Voltage Trajectories Using Pre-trained and Finetuned Attention-Driven Neural Operators}},
  author={Mollaali, Amirhossein and Zufferey, Gabriel and Constante-Flores, Gonzalo and Moya, Christian and Li, Can and Lin, Guang and Yue, Meng},
  journal={{arXiv Preprint arXiv:2410.24162}},
  year={2024}
}

@article{zhang2024multioperator,
  title={{DeepONet as a Multi-Operator Extrapolation Model: Distributed Pretraining with Physics-Informed Fine-Tuning}},
  author={Zhang, Zecheng and Moya, Christian and Lu, Lu and Lin, Guang and Schaeffer, Hayden},
  journal={{arXiv Preprint arXiv:2411.07239}},
  year={2024}
}

@article{lin2023bdeeponet,
  title={{B-DeepONet: An Enhanced Bayesian DeepONet for Solving Noisy Parametric PDEs Using Accelerated Replica Exchange SGLD}},
  author={Lin, Guang and Moya, Christian and Zhang, Zecheng},
  journal={{Journal of Computational Physics}},
  volume={473},
  pages={111713},
  year={2023}
}

@article{zhang2024energy,
  title={{Energy-Dissipative Evolutionary Deep Operator Neural Networks}},
  author={Zhang, Jiahao and Zhang, Shiheng and Shen, Jie and Lin, Guang},
  journal={{Journal of Computational Physics}},
  volume={498},
  pages={112638},
  year={2024}
}

@article{moya2023bayesian,
  title={{Bayesian, Multi-Fidelity Operator Learning for Complex Engineering Systems -- A Position Paper}},
  author={Moya, Christian and Lin, Guang},
  journal={{Journal of Computing and Information Science in Engineering}},
  volume={23},
  number={6},
  pages={060814},
  year={2023}
}

@article{zhang2024d2no,
  title={{D2NO: Efficient Handling of Heterogeneous Input Function Spaces with Distributed Deep Neural Operators}},
  author={Zhang, Zecheng and Moya, Christian and Lu, Lu and Lin, Guang and Schaeffer, Hayden},
  journal={{Computer Methods in Applied Mechanics and Engineering}},
  volume={428},
  pages={117084},
  year={2024}
}

@article{zhang2024bayesianmultiscale,
  title={{Bayesian Deep Operator Learning for Homogenized to Fine-Scale Maps for Multiscale PDE}},
  author={Zhang, Zecheng and Moya, Christian and Leung, Wing Tat and Lin, Guang and Schaeffer, Hayden},
  journal={{Multiscale Modeling \& Simulation}},
  volume={22},
  number={3},
  year={2024}
}

@article{moya2023deeponetgrid,
  title={{DeepONet-Grid-UQ: A Trustworthy Deep Operator Framework for Predicting the Power Grid's Post-Fault Trajectories}},
  author={Moya, Christian and Zhang, Shiqi and Yue, Meng and Lin, Guang},
  journal={{Neurocomputing}},
  volume={535},
  pages={166--182},
  year={2023}
}

@article{zheng2024hompinns,
  title={{HomPINNs: Homotopy Physics-Informed Neural Networks for Solving the Inverse Problems of Nonlinear Differential Equations with Multiple Solutions}},
  author={Zheng, Haoyang and Huang, Yao and Huang, Ziyang and Hao, Wenrui and Lin, Guang},
  journal={{Journal of Computational Physics}},
  volume={500},
  pages={112751},
  year={2024}
}

\end{document}